\pdfoutput=1
\documentclass[letterpaper]{article}
\usepackage[preprint]{aaai2027}
\usepackage[hyphens]{url}
\usepackage{graphicx}
\usepackage{natbib}
\usepackage{caption}
\usepackage{amsmath,amssymb,amsthm,mathtools}
\usepackage{algorithm}
\usepackage[noend]{algpseudocode}
\usepackage{booktabs}
\usepackage{tikz}\usetikzlibrary{arrows.meta,positioning,calc,fit,backgrounds,shapes.geometric}

\usepackage{enumitem}
\copyrighttext{Extended version of the paper accepted at AAAI-27. Appendices A--J contain the proofs, experimental protocols and reproducibility details.}

\newtheorem{theorem}{Theorem}[section]
\newtheorem{lemma}[theorem]{Lemma}
\newtheorem{corollary}[theorem]{Corollary}

\theoremstyle{definition}
\newtheorem{assumption}[theorem]{Assumption}
\newtheorem{remark}[theorem]{Remark}
\newtheorem{openproblem}[theorem]{Open Problem}

\newcommand{\cA}{\mathcal{A}}
\newcommand{\R}{\mathbb{R}}
\newcommand{\E}{\mathbb{E}}
\newcommand{\Prob}{\mathbb{P}}
\newcommand{\tO}{\widetilde{O}}

\DeclareMathOperator{\supp}{supp}
\DeclareMathOperator{\sign}{sign}
\DeclareMathOperator{\Reg}{Reg}
\newcommand{\thmin}{\theta_{\min}}
\newcommand{\Cq}{C_{\mathrm{qme}}}

\title{Sparse Quantum Linear Bandits with Polylogarithmic Regret}
\author{Jiarui Hu, Wenzhi Chen, Lijun Chen}

\affiliations{%
  Department of Computer Science, University of Colorado Boulder\\
  430 UCB, Boulder, CO 80309-0430, USA\\
  hubery.hu@colorado.edu, wenzhi.chen@colorado.edu, lijun.chen@colorado.edu%
}
\begin{document}

\maketitle

\begin{abstract}

We study sparse linear bandits with an unknown $s$-sparse parameter $\theta\in\mathbb R^d$ under quantum reward access, where the learner queries actions through oracles that encode reward distributions. For rewards with variance at most $\sigma^2$, quantum mean estimation (QME) estimates a reward mean to accuracy $\varepsilon$ using $\widetilde O(\sigma/\varepsilon)$ oracle queries, compared with $\widetilde O(\sigma^2/\varepsilon^2)$ samples for classical estimation. We study how this reduction in query complexity translates into regret bounds for sparse linear bandits. Our algorithms use QME-based group tests to locate nonzero coordinates over successive phases while continually refining the current action to keep regret small. This yields expected regret that grows polylogarithmically in the horizon $T$. On $[-1,1]^d$, the regret is $\widetilde O\!\left((s^2\sigma+s\|\theta\|_1)\log(2d)\,\mathrm{polylog}\,T\right)$, with polylogarithmic dependence on dimension at fixed sparsity and signal norm. On the Euclidean unit ball, the regret is $\widetilde O\!\left((s\sqrt d\,\sigma+s\|\theta\|_2\log(2d))\,\mathrm{polylog}\,T\right)$, sublinear in dimension under the same convention. Our staged-oracle lower bounds establish near-optimal dimension dependence in the regimes considered. Numerical simulations on both action sets show regret trends consistent with our theoretical analysis.
\end{abstract}

\begin{links}
\link{Code}{https://github.com/jiaruihub/qslb}
\end{links}

\section{Introduction}\label{sec:intro}

In a stochastic linear bandit, a learner repeatedly selects an action $x\in\cA\subseteq\R^d$ and observes a random reward with mean $\langle x,\theta\rangle$, where $\theta\in\R^d$ is unknown. The goal is to minimize cumulative regret over $T$ rounds relative to the action with the highest mean reward~\citep{LS2020}. When only $s\ll d$ features affect the reward, we seek regret bounds that depend primarily on the sparsity $s$ and only weakly on the ambient dimension $d$. Using confidence sets constructed from online predictions, \citet{AYPS2012} obtain a gap-free bound of $\tO(\sqrt{sdT})$, which still grows polynomially in both $d$ and $T$.

Quantum reward access can improve the dependence on $T$. For each action, the learner can coherently query a unitary encoding its reward distribution~\citep{WanEtAl2022}. For rewards with variance at most $\sigma^2$, quantum mean estimation (QME) reduces the cost of estimating a mean to high precision $\varepsilon$ from $\tO(\sigma^2/\varepsilon^2)$ classical samples to $\tO(\sigma/\varepsilon)$ oracle queries~\citep{Montanaro2015,KO2023}. Using this speedup, \citet{WanEtAl2022} obtain a regret bound for dense linear bandits that is polylogarithmic in $T$ but quadratic in $d$. We ask whether sparsity can reduce the dependence on $d$ while preserving polylogarithmic regret in $T$ without assuming a minimum signal strength. A full coordinate scan requires at least $d$ queries, and exact support recovery may require more than $T$ when signals are weak. Even a short search can incur substantial regret if the queried actions have large reward gaps.

We consider the hypercube $[-1,1]^d$ and the Euclidean unit ball $B_2^d$. Our algorithms use QME-based pooled tests and binary splitting to search for coordinates $i$ with $|\theta_i|$ above a threshold. Successive phases lower this threshold to detect weaker signals while refining the current action. On the hypercube, probes preserve certified signs, so only unresolved coordinates contribute to regret. On the ball, we first estimate the optimal direction and then probe nearby unit vectors whose regret scales quadratically with their angular error. In both cases, lower per-query regret offsets the extra queries needed for higher precision.

Both algorithms achieve polylogarithmic expected regret in $T$ without requiring a minimum signal strength. For fixed sparsity and signal norm, the regret depends polylogarithmically on $d$ over the hypercube and scales as $\sqrt{d}$ up to logarithmic factors over the Euclidean unit ball. Table~\ref{tab:rates} presents the complete regret bounds and compares them with existing results. Our staged-oracle lower bounds show that the dimension dependence is near-optimal in the regimes specified in Section~\ref{sec:lower}.

\begin{table*}[t]
\centering
\footnotesize

\begin{tabular}{@{}lp{3.02cm}p{5.48cm}l@{}}
\toprule
Setting & Method & Regret bound & Reference \\
\midrule
data-rich
& confidence sets
& $\tO(\sqrt{sdT})$
& \citet{AYPS2012} \\

data-poor
& classical ESTC
& $\tO\!\left((R_{\max}s^2 T^2/C_{\min}(\cA)^2)^{1/3}\right)$
& \citet[Thm.~4.2]{HLW2020} \\

hypercube
& classical SETC
& $\tO(s\sqrt{T})$
& \citet{LCS2015} \\

data-poor
& Warm-PopArt ETC
& $\tO\!\left((R_{\max}s^2\sigma^2H_*^2T^2)^{1/3}\right)$
& \citet[Thm.~3]{PopArt2022} \\

dense
& QLinUCB2
& $\tO\!\left(\sigma d^2\,\mathrm{polylog}\,T\right)$
& \citet[Thm.~4]{WanEtAl2022} \\

hypercube
& single commit
& $\tO\!\left(s\sqrt{B_1\sigma T\log(2d)}\right)$
& Thm.~\ref{thm:gfcube} \\

hypercube
& \textbf{phased}
& $\tO\!\left((s^2\sigma+s\|\theta\|_1)\log(2d)\,\mathrm{polylog}\,T\right)$
& Thm.~\ref{thm:cube} \\

ball
& single commit
& $\tO\!\left(s^{2/3}d^{1/3}(\sigma^2B_2)^{1/3}T^{1/3}
 +s\sqrt d\,\sigma\right)$
& Thm.~\ref{thm:gfsphere} \\

ball
& \textbf{phased}
& $\tO\!\left((s\sqrt d\,\sigma+s\|\theta\|_2\log(2d))\,\mathrm{polylog}\,T\right)$
& Thm.~\ref{prop:horizonfree} \\

hypercube
& staged lower bound
& $\Omega(s\sigma)$
& Thm.~\ref{thm:cubereglb} \\

ball
& staged lower bound
& $\Omega(\sqrt d\,\sigma)$
& Thm.~\ref{thm:reglb} \\
\bottomrule
\end{tabular}
\caption{Regret bounds under each paper's assumptions. The last six rows are ours. $\tO$ suppresses logarithmic factors. We display the horizon dependence separately. $C_{\min}$ and $H_*^2$ describe exploration designs and $R_{\max}$ bounds mean rewards. The classical exploration bounds use sub-Gaussian noise with the cited normalizations. Single-commit rates use $B_1\ge\|\theta\|_1$ and $B_2\asymp\|\theta\|_2$ and omit additive query floors (Appendix~\ref{app:singlecommit}). Section~\ref{sec:lower} specifies the lower-bound regimes.}
\label{tab:rates}
\end{table*}

\paragraph{Related Work.} Early quantum algorithms for best-arm identification allow queries in superposition over arms~\citep{Casale2020,WYLC2021}. Using a separate reward oracle for each action, \citet{WanEtAl2022} obtain polylogarithmic regret for multi-armed and stochastic linear bandits. Subsequent work covers heavy-tailed rewards~\citep{WGAW2023}, kernelized bandits~\citep{Hikima2024}, and non-stationary bandits under a variation budget~\citep{Hu2027Variation}. In quantum-state bandits, learners choose observables to measure on an unknown quantum state~\citep{LHT2022}.

Q-Lasso-OFU is a two-phase quantum algorithm for sparse linear bandits with logarithmic dependence on $d$~\citep{Hu2026Sparse}. Once $T$ exceeds the identification time, its cumulative regret bound is independent of $T$ but depends on a positive lower bound on nonzero coefficient magnitudes. We progressively lower the detection threshold and control regret from unresolved coordinates without this assumption.

Classical methods use confidence sets~\citep{AYPS2012} or sparse regression. In the data-poor regime, ESTC combines optimized exploration with Lasso before committing to an action~\citep{HLW2020}. PopArt improves geometry-dependent bounds through sparse regression and experimental design~\citep{PopArt2022}. \citet{LCS2015} give sparsity-adaptive guarantees on the hypercube. Other approaches include Bayesian information-directed sampling~\citep{HLD2021} and contextual Thresholded Lasso, which achieves logarithmic regret in $T$ under a margin condition~\citep{Ariu2022}.

For support identification, we adapt binary splitting~\citep{Hwang1972}, selecting pools classically and estimating signed sums with QME. Quantum group testing permits coherent OR queries over subsets~\citep{AM2014,Belovs2015}. For local exploration on the unit sphere, \citet{LT2024} obtain polylogarithmic minimax regret when the noise scale vanishes near the optimum. Our ball algorithm uses QME for local refinement with bounded, potentially nonvanishing reward variance.

\section{System Model}\label{sec:setup}

We consider a stochastic linear bandit with a compact action set $\cA\subseteq\R^d$ and an unknown parameter $\theta\in\R^d$. Each action $x\in\cA$ has mean reward $\langle x,\theta\rangle$. Let $x_t\in\cA$ denote the action used at the $t$-th oracle query, and let $x^\star\in\arg\max_{x\in\cA}\langle x,\theta\rangle$ be an optimal action. Define the regret of action $x$ as ${\Delta(x)=\langle x^\star-x,\theta\rangle}$. Our goal is to minimize the expected cumulative regret $\Reg(T)=\E\left[\sum_{t=1}^T\Delta(x_t)\right]$.

\begin{assumption}\label{ass:model}
The parameter $\theta$ is $s$-sparse, meaning that its support $S=\supp(\theta)$ satisfies $|S|\le s$ for $1\le s\le d$. For every action $x\in\cA$, its reward has mean $\langle x,\theta\rangle$ and variance at most $\sigma^2$, where $\sigma>0$ is known.
\end{assumption}

Following \citet{WanEtAl2022}, we associate a quantum reward oracle with each action.

\begin{assumption}\label{ass:oracle}
For each classically chosen action $x\in\cA$, the learner has access to a unitary $U_x$ encoding its reward distribution via
\[
U_x|0\rangle=\sum_\omega\sqrt{p_x(\omega)}\,|\omega\rangle|y_x(\omega)\rangle,
\]
where $p_x(\omega)$ is the probability of outcome $\omega$ and $y_x(\omega)\in\R$ is its reward. The learner can also apply $U_x^\dagger$ and controlled versions of both operations. Measuring the reward register of $U_x|0\rangle$ gives a classical reward sample.
\end{assumption}

\begin{figure*}[t]
\centering

\includegraphics[width=\textwidth]{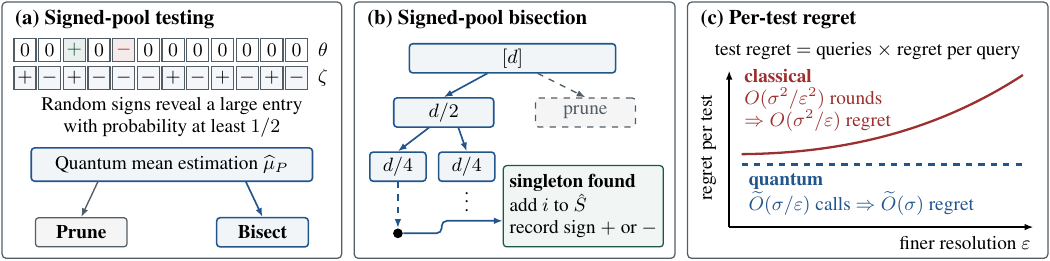}

\caption{Signed pooling and refinement. (a) A random sign pattern exposes a large coefficient with probability at least $1/2$. (b) The search splits surviving blocks down to singletons. One path is shown in detail. (c) At a per-query gap of order $\varepsilon$, QME cancels the precision dependence of the leading test cost. The schematic omits geometry, sparsity and confidence factors.}
\label{fig:overview}
\end{figure*}

The reward oracle in Assumption~\ref{ass:oracle} can be realized through efficient state preparation and coherent simulation of the reward-generating process, including the required inverse and controlled operations. Access to classical reward samples alone is insufficient.

One example is online portfolio selection~\citep{LiHoi2014}, where a stochastic market simulator can generate asset returns and evaluate the reward of a chosen portfolio, while the mean return vector remains unknown to the learner. Our framework also applies to settings where rewards are generated directly by a quantum system or simulator. For example, in experiments motivated by quantum~control \mbox{\citep{Baum2021}}, the learner may select a measurement whose expected outcome is linear in the chosen action~\citep{LHT2022}. Appendix~\ref{app:implementation} describes both constructions and their assumptions.

Each forward, inverse, controlled or padding call at $x$ counts as one round and incurs regret $\Delta(x)$. Thus $q$ oracle calls to estimate the mean at $x$ incur regret $q\Delta(x)$. If the budget expires during estimation, all executed calls count and no estimate is returned. Under Assumptions~\ref{ass:model}--\ref{ass:oracle}, quantum mean estimation (QME) gives the following guarantee.

\begin{theorem}[Quantum mean estimation, \citealp{KO2023}]\label{thm:qmc}
There is an absolute constant $\Cq$ such that, for every $x\in\cA$, $\varepsilon>0$ and $0<\delta<1/2$, a procedure $\mathrm{QME}(x,\varepsilon,\delta)$ with coherent access to $U_x$ returns an estimate $\hat\mu$ satisfying
\[
\Prob\bigl[|\hat\mu-\langle x,\theta\rangle|>\varepsilon\bigr]\le\delta
\]
using exactly $\left\lceil\Cq\max\{1,\sigma/\varepsilon\}\log(1/\delta)\right\rceil$ oracle calls after padding any unused calls at the same action $x$.
\end{theorem}

We study the hypercube $\cA=B_\infty^d=[-1,1]^d$ and the Euclidean ball $\cA=B_2^d=\{x\in\R^d:\|x\|_2\le1\}$. For $d\ge2$, the cube has flat faces and nonsmooth corners, and the ball has a smooth boundary. On the cube, $x^\star=\sign(\theta)$ achieves the optimal mean reward $\|\theta\|_1$. Knowing the signs of the nonzero coordinates suffices because coordinates with $\theta_i=0$ do not affect the mean reward. On the ball, the optimal direction also depends on the relative magnitudes of the nonzero coordinates. For $\theta\ne0$, the optimal action ${x^\star=\theta/\|\theta\|_2}$ has mean reward $\|\theta\|_2$.\footnote{Our ball algorithms play only on the boundary sphere $\mathbb S^{d-1}$, which always contains an optimal action. Their regret guarantees therefore extend to $B_2^d$. The lower bounds allow actions throughout $B_2^d$.}

\section{Signed-Pool Bisection and Identification}\label{sec:detect}

In both geometries, we use bisection to locate large coefficients of $\theta$. Given a target resolution $\varepsilon>0$, we seek to identify every coordinate $i$ with $|\theta_i|>\varepsilon$, estimate its value and recover its sign.

For a nonempty block $P\subseteq[d]$ and signs $\zeta\in\{\pm1\}^P$, define the signed pool $v=\zeta\odot\mathbf1_P$, where $\odot$ denotes coordinatewise multiplication and $v$ is zero outside $P$. The action $x=\rho(P)v$ has mean $\rho(P)\sum_{i\in P}\zeta_i\theta_i$, where $\rho(P)=1$ on the cube and $\rho(P)=|P|^{-1/2}$ on the ball. Random signs prevent systematic cancellation within a pool.

\begin{lemma}\label{lem:signanti}
Let $a_P=\max_{i\in P}|\theta_i|$ and let $\zeta$ be selected uniformly from $\{\pm1\}^P$. Then $\Prob\bigl(\bigl|\sum_{i\in P}\zeta_i\theta_i\bigr|\ge a_P\bigr)\ge1/2$.
\end{lemma}
The proof appears in Appendix~\ref{app:identification}.

\begin{algorithm}[htb]
\caption{\textsc{Test}$(P,\varepsilon,\delta)$}\label{alg:test}
\begin{algorithmic}[1]
\State $R\gets\lceil\log_2(2/\delta)\rceil$, $\rho\gets\rho(P)$
\For{$r=1,\ldots,R$}
\State Draw fresh $\zeta^{(r)}\sim\mathrm{Unif}\{\pm1\}^P$
\State $\hat\mu_r\gets\mathrm{QME}(\rho\zeta^{(r)}\odot\mathbf1_P,\rho\varepsilon/4,\delta/(2R))$
\EndFor
\State \Return \textsc{NonEmpty} if $\max_r|\hat\mu_r|>\rho\varepsilon/2$, else \textsc{Empty}
\end{algorithmic}
\end{algorithm}

\begin{algorithm}[htb]
\caption{\textsc{SignedPoolBisection}$(\varepsilon,\delta)$}\label{alg:bisect}
\begin{algorithmic}[1]
\State queue $\gets\{[d]\}$, $\hat S\gets\emptyset$, $m\gets0$ if standalone
\While{queue is nonempty}
\State Pop $P$, $m\gets m+1$, $\delta_m\gets\delta/(2m^2)$
\If{$|P|\ge2$}
\If{$\textsc{Test}(P,\varepsilon,\delta_m)=\textsc{NonEmpty}$}
\State Enqueue both balanced halves of $P$
\EndIf
\Else
\State $P=\{i\}$, $\hat\theta_i\gets\mathrm{QME}(e_i,\varepsilon/4,\delta_m)$
\If{$|\hat\theta_i|>\varepsilon/2$}
\State $\hat S\gets\hat S\cup\{i\}$
\EndIf
\EndIf
\EndWhile
\State \Return $(\hat S,\hat\theta_{\hat S})$
\end{algorithmic}
\end{algorithm}

Algorithm~\ref{alg:test} draws $R$ independent sign patterns. If $a_P>\varepsilon$, Lemma~\ref{lem:signanti} implies that the probability that all $R$ signed sums have magnitude at most
$\varepsilon$ is at most $2^{-R}\le\delta/2$. With probability at least $1-\delta/2$, all QME estimates have error at most $\rho(P)\varepsilon/4$. Thus, with probability at least $1-\delta$,
\textsc{Empty} implies $a_P\le\varepsilon$, while \textsc{NonEmpty} implies $P\cap S\ne\emptyset$.
The test requires $O(\max\{1,\sigma/(\rho(P)\varepsilon)\}\log^2(2/\delta))$ queries (Lemma~\ref{lem:test}).

Algorithm~\ref{alg:bisect} splits surviving blocks and estimates singletons directly (Figure~\ref{fig:overview}). Each pool test or singleton estimate counts as one statistical operation. We assign the $m$th operation a failure probability $\delta_m=\delta/(2m^2)$, so that $\sum_{m\ge1}\delta_m<\delta$. A standalone search initializes $m=0$. A nested search initializes its own queue and output set but continues the caller's counter.

\begin{theorem}\label{thm:bisect}
For either geometry under Assumptions~\ref{ass:model}--\ref{ass:oracle}, a standalone run of Algorithm~\ref{alg:bisect} with $0<\delta<1$ satisfies the following with probability at least $1-\delta$.
(a) $\hat S\subseteq S$, and for every $i\in\hat S$, $\sign(\hat\theta_i)=\sign(\theta_i)$ and $|\hat\theta_i-\theta_i|\le\varepsilon/4$.
(b) Each $i\notin\hat S$ has $|\theta_i|\le\varepsilon$.
(c) At most $1+2s\lceil\log_2 d\rceil$ operations are executed.
(d) For $\varepsilon\le\sigma$, the query count is
\[
 O\!\left(\frac{\sigma}{\varepsilon}\log^2\!\frac{2s\log(2d)}{\delta}\right)
 \begin{cases}
 s\log(2d)&\text{on the cube},\\
 \sqrt{sd}&\text{on the ball}.
 \end{cases}
\]
\end{theorem}

On the event in Theorem~\ref{thm:bisect}, every surviving block contains a nonzero coordinate. Since blocks at the same depth are disjoint, at most $s$ survive, so at most $2s$ nodes are tested at the next depth. This gives $O(s\log(2d))$ operations. On the cube, $\rho(P)=1$. On the ball, normalization increases the precision cost by a factor of $\sqrt{|P|}$. Summing these weights over all tested blocks gives $O(\sqrt{sd})$ (Appendix~\ref{app:identification}). The single-commit regret bounds in Table~\ref{tab:rates} grow polynomially in $T$ (Appendix~\ref{app:singlecommit}).

Suppose estimating a mean to accuracy $\varepsilon$ incurs $O(\varepsilon)$ regret per query. At fine resolutions and fixed confidence, classical averaging uses $O(\sigma^2/\varepsilon^2)$ samples and incurs $O(\sigma^2/\varepsilon)$ regret. QME uses $\tO(\sigma/\varepsilon)$ queries and incurs $\tO(\sigma)$ regret. Sections~\ref{sec:cube} and~\ref{sec:polylog} construct probes that achieve this cancellation.

\section{Adaptive Refinement on the Hypercube}\label{sec:cube}

In phase $k$, \textsc{PhasedBisection} adapts the bisection scheme of Section~\ref{sec:detect} to search the unresolved set $U=[d]\setminus\hat S$ at threshold $\tau_k=\sigma2^{-k}$. The action $\hat x$ records the certified signs on $\hat S$ and is zero elsewhere. With correct signs, $\Delta(\hat x)$ equals the unresolved mass $M=\sum_{i\in U}|\theta_i|$. Each time we certify a sign, we immediately update $\hat x$ and reduce $M$.

\begin{lemma}\label{lem:cubeprobe}
For $P\subseteq U$ and $\zeta\in\{\pm1\}^P$, let $v=\zeta\odot\mathbf1_P$ and $Z=\sum_{i\in P}\zeta_i\theta_i$. With correct certificates, the actions $\hat x\pm v$ belong to $\{-1,0,1\}^d$ and satisfy
\[
\langle\hat x\pm v,\theta\rangle=\|\theta\|_1-M\pm Z,\quad \Delta(\hat x\pm v)=M\mp Z\le2M.
\]
\end{lemma}
\begin{proof}
The supports of $\hat x$ and $v$ are disjoint. Moreover, $\langle\hat x,\theta\rangle=\|\theta\|_1-M$ and $|Z|\le\sum_{i\in P}|\theta_i|\le M$.
\end{proof}

Both probes agree with $x^\star$ on every certified coordinate. The certified coordinates contribute $\|\theta\|_1-M$ to both mean rewards. Taking the difference cancels this common contribution and isolates the signed sum $Z$. From estimates $\hat\mu^\pm$ of the two means, we obtain $\widehat Z=(\hat\mu^+-\hat\mu^-)/2$. If both estimates are accurate to $\tau_k/8$, so is $\widehat Z$. No separate initialization is required because the symmetric probes remain valid at $\hat x=0$.

For a nonsingleton pool $P$, \textsc{EstimatePoolTest} draws $R=\lceil\log_2(2/\delta_m)\rceil$ independent sign patterns. For each pattern, it estimates both means to accuracy $\tau_k/8$ with failure probability $\delta_m/(4R)$ per estimate. It retains $P$ if $\max_r|\widehat Z_r|>\tau_k/2$. For a singleton $P=\{i\}$, \textsc{CoordEstimate} uses the actions $\hat x\pm e_i$ with the same accuracy and failure probability $\delta_m/2$ per estimate (Appendix~\ref{app:hypercube}).

\begin{algorithm}[htb]
\caption{\textsc{PhasedBisection}$(T,\sigma,\delta)$}\label{alg:cubemain}
\begin{algorithmic}[1]
\State $\hat S\gets\emptyset$, $\hat x\gets0$, $m\gets0$
\For{$k=0,1,2,\ldots$ while budget remains}
  \State $\tau_k\gets\sigma2^{-k}$, queue $\gets\{[d]\setminus\hat S\}$
  \If{$\hat S=[d]$} \State commit to $\hat x$ and stop searching \EndIf
  \While{queue nonempty and budget remains}
    \State pop $P$, $m\gets m+1$, $\delta_m\gets\delta/(2m^2)$
    \If{$|P|\ge2$}
      \State $z\gets\textsc{EstimatePoolTest}(\hat x,P,\tau_k,\delta_m)$
      \If{$z=\text{\textsc{NonEmpty}}$} \State enqueue both halves \EndIf
    \Else
      \State Let $P=\{i\}$
      \State $\hat\theta_i\gets\textsc{CoordEstimate}(\hat x,i,\tau_k,\delta_m)$
      \If{$|\hat\theta_i|>3\tau_k/4$}
        \State add $i$ to $\hat S$, $\hat x_i\gets\sign(\hat\theta_i)$
      \EndIf
    \EndIf
  \EndWhile
\EndFor
\end{algorithmic}
\end{algorithm}

The confidence schedule of Section~\ref{sec:detect} ensures that the guarantees of Lemma~\ref{lem:cubetest} hold simultaneously for all completed operations with probability at least $1-\delta$. On this event, every singleton estimate satisfying $|\hat\theta_i|>3\tau_k/4$ has the correct sign. For any unresolved coordinate $i$ with $|\theta_i|\ge\tau_k$, every pool containing $i$ passes the test. Thus, if phase $k$ completes, the search reaches $\{i\}$ and obtains $|\hat\theta_i|\ge7\tau_k/8$. The algorithm immediately records the sign in $\hat x$ and excludes $i$ from subsequent pools.

After phase $k-1$, every unresolved coordinate has magnitude below $\tau_{k-1}$. Thus, for $k\ge1$, the unresolved mass satisfies $M\le s\tau_{k-1}=2s\tau_k$. Lemma~\ref{lem:cubeprobe} bounds the regret of each query by $4s\tau_k$. At threshold $\tau_k$, each operation incurs
\[
\underbrace{O(s\tau_k)}_{\text{regret per query}}\cdot\underbrace{\tO(\sigma/\tau_k)}_{\text{queries per operation}}=\tO(s\sigma).
\]
By the counting argument in Section~\ref{sec:detect}, each phase uses $O(s\log(2d))$ operations, giving $\tO(s^2\sigma\log(2d))$ regret per phase for $k\ge1$. A completed search of a nonempty unresolved set requires at least one QME call at accuracy $\tau_k/8$, which costs $\Omega(2^k)$ queries. Hence only $O(\log(2+T))$ phases can begin. In phase $0$, we have $M\le\|\theta\|_1$, so each query incurs at most $2\|\theta\|_1$ regret.

\begin{theorem}\label{thm:cube}
Suppose $\{-1,0,1\}^d\subseteq\cA\subseteq[-1,1]^d$ and Assumptions~\ref{ass:model}--\ref{ass:oracle} hold. Algorithm~\ref{alg:cubemain}, with $\delta=\min\{1/4,T^{-2}\}$, satisfies for every $T\ge1$
\[
\Reg(T)\le C s\log(2d)\log^2(2dT)
\bigl(\|\theta\|_1+s\sigma\log(2+T)\bigr)
\]
for an absolute constant $C$ (Appendix~\ref{app:hypercube}).
\end{theorem}

\section{Adaptive Refinement on the Euclidean Ball}\label{sec:polylog}

On the Euclidean ball, normalizing perturbed actions keeps them on the unit sphere but makes their mean rewards nonlinear in the perturbation. Small directional errors incur only quadratic regret. \textsc{PhasedDirectionRefinement} therefore estimates the optimal direction and then probes near the current estimate. The algorithm does not know $B=\|\theta\|_2$.

Algorithm~\ref{alg:initialize} halves the resolution until a random signed probe passes the test. Starting at this resolution, it repeats bisection at finer scales until the estimated norm is at least twelve times the error bound. Each search resets its queue and output set but continues the counter $m$. Small $B$ can prolong initialization but limits regret per query to $2B$.

\begin{algorithm}[htb]
\caption{\textsc{InitializeBall}$(T,s,\sigma,\delta)$}\label{alg:initialize}
\begin{algorithmic}[1]
\State $\varepsilon_0\gets\sigma dT$
\For{$j=0,1,\ldots$}
  \State $\varepsilon\gets\varepsilon_0 2^{-j}$, $m\gets m+1$, $\delta_m\gets\delta/(2m^2)$
  \For{$r=1,2$}
    \State Draw fresh $\zeta^{(r)}\sim\mathrm{Unif}\{\pm1\}^d$, $u_r\gets\zeta^{(r)}/\sqrt d$
    \State $\hat\mu_r\gets\mathrm{QME}(u_r,\varepsilon/(4\sqrt d),\delta_m/4)$
  \EndFor
  \If{$\max_r|\hat\mu_r|>3\varepsilon/(4\sqrt d)$}
    \State $\bar\varepsilon\gets\varepsilon$ and break
  \EndIf
\EndFor
\For{$j=0,1,\ldots$}
  \State $\widetilde\varepsilon_j\gets\bar\varepsilon2^{-j}$
  \State $(\hat S^{(j)},\hat\theta^{(j)})\gets$ bisection at $\widetilde\varepsilon_j$
  \If{$\|\hat\theta^{(j)}\|_2\ge12\sqrt{2s}\,\widetilde\varepsilon_j$}
    \State $J\gets j$ and break
  \EndIf
\EndFor
\For{$r=1,2$}
  \State $(\hat S_0,\hat\theta_0)\gets$ bisection at $\widetilde\varepsilon_J/2^r$
\EndFor
\State Set $\hat\theta_0$ to zero off $\hat S_0$, $\hat B\gets\|\hat\theta_0\|_2$
\State \Return \textsc{Initialized}$(\hat S_0,\hat\theta_0,\hat B)$
\end{algorithmic}
\end{algorithm}

On the joint accuracy event of probability at least $1-\delta$, each completed bisection gives $\|\hat\theta^{(j)}-\theta\|_2\le E_j:=\sqrt{2s}\,\widetilde\varepsilon_j$ after zero extension (Theorem~\ref{thm:bisect}(a)--(b)). At the stopping index $J$, the reverse triangle inequality gives $B\ge\|\hat\theta^{(J)}\|_2-E_J\ge11E_J$. Two further halvings give $E_J/4\le B/44$. If initialization completes and $B>0$,
\begin{equation}\label{eq:init-contract-main}
\begin{gathered}
\varnothing\ne\hat S_0\subseteq S,\qquad \hat B=\|\hat\theta_0\|_2,\\
\|\hat\theta_0-\theta\|_2\le B/44,\qquad |\hat B-B|\le B/44.
\end{gathered}
\end{equation}

Initialization does not require exact support recovery. If the budget is exhausted before initialization completes, Algorithm~\ref{alg:initialize} returns \textsc{BudgetExhausted} without normalizing an unfinished estimate. When $B=0$, every query incurs zero regret. For $\delta=\min\{1/4,T^{-2}\}$, the expected regret of initialization, including truncated runs, is at most
\begin{equation}\label{eq:init-regret-main}
Cs\sqrt d\,\sigma\log^2(2dT)+CsB\log(2d)\log^3(2dT)
\end{equation}
for an absolute constant $C$ (Lemma~\ref{lem:initialization}, Appendix~\ref{app:initialization}).

After initialization, phase $k$ of Algorithm~\ref{alg:pdr} searches for new coordinates and refines the current direction $\hat x_k$. For $B>0$, we maintain the following invariant on the joint accuracy event:
\begin{equation}\label{eq:ball-invariant-main}
\|\hat\theta_k-\theta\|_2\le B\rho_k/4,\qquad \rho_k=2^{-k}/11.
\end{equation}
Equation~\eqref{eq:init-contract-main} establishes the invariant at $k=0$. For $\hat x_k=\hat\theta_k/\|\hat\theta_k\|_2$, the identity $\Delta(\hat x_k)=\tfrac B2\|\hat x_k-\theta/B\|_2^2$ gives regret $O(B\rho_k^2)$. To refine the direction, we estimate the tangent component $P_\perp\theta=(I-\hat x_k\hat x_k^\top)\theta$ using symmetric normalized perturbations.

\begin{lemma}\label{lem:probe}
Let $\|\hat x\|_2=\|u\|_2=1$, write $a=\langle\hat x,\theta\rangle$, $c=\langle\hat x,u\rangle$, and $P_\perp=I-\hat x\hat x^\top$. For $0<\gamma\le1/4$, define
\[
x_{\pm\gamma}
=\frac{\hat x\pm\gamma u}{\|\hat x\pm\gamma u\|_2},
\qquad
D_\gamma
:=\frac{\langle x_\gamma,\theta\rangle-\langle x_{-\gamma},\theta\rangle}{2\gamma}.
\]
Then
\[
\bigl|D_\gamma-\langle u,P_\perp\theta\rangle\bigr|
\le3\|\theta\|_2\gamma^2.
\]
\end{lemma}

The $O(B\gamma^2)$ bias bound in Lemma~\ref{lem:probe} can exceed the accuracy required for detection and refinement. To reduce this bias, we expand $(1+2c\gamma+\gamma^2)^{-1/2}$ in powers of $\gamma$. In the symmetric difference, odd coefficients multiply $a$, while even coefficients multiply $\langle u,\theta\rangle$. The coefficients depend only on the known inner product $c$. Let $\beta_n(c)$ be the degree-$n$ Legendre polynomial evaluated at $-c$, and set
\[
P_\ell(c,z)=\sum_{j=0}^{\ell}\beta_{2j+1}(c)z^j,\quad Q_\ell(c,z)=\sum_{j=0}^{\ell}\beta_{2j}(c)z^j.
\]
Given estimates $\hat D_\gamma$ of $D_\gamma$ and $\hat a$ of $a$, compute
\begin{equation}\label{eq:corrected-main}
\widehat O^{(\ell)}_\gamma(u)=\frac{\hat D_\gamma-\hat a P_\ell(c,\gamma^2)}{Q_\ell(c,\gamma^2)}-\hat a c.
\end{equation}

\begin{lemma}\label{lem:probecorr}
For any integer $\ell\ge0$, if $|\hat D_\gamma-D_\gamma|\le\eta$ and $0<\gamma\le1/8$, then, uniformly over $c\in[-1,1]$,
\begin{equation}\label{eq:probecorrbound}
\begin{split}
|\widehat O^{(\ell)}_\gamma(u)-\langle u,P_\perp\theta\rangle|
\le{}&\tfrac54\eta+3|a-\hat a|\gamma^2\\
&+3B\gamma^{2\ell+2}.
\end{split}
\end{equation}
When $c=0$, $P_\ell=0$ and the estimate is independent of $\hat a$.
\end{lemma}

To estimate $D_\gamma$ to accuracy $\eta$, \textsc{ProbeEstimate} estimates both action means to
accuracy $\gamma\eta$ and splits the failure budget equally between the two estimates. This requires $\tO(1+\sigma/(\gamma\eta))$ queries (Appendix~\ref{app:sphere-probes}).

In phase $k$, Algorithm~\ref{alg:pdr} searches the unresolved set $U_k=[d]\setminus\hat S_k$. For $P\subseteq U_k$ of size $r>1$, \textsc{ProbePoolTest} uses $u=\zeta\odot\mathbf1_P/\sqrt r$. Since $u$ and $\hat x_k$ have disjoint supports, $c=0$. The procedure adapts the signed-pool test of Algorithm~\ref{alg:test} using~\eqref{eq:corrected-main} with difference accuracy $\tau_k/(10\sqrt r)$ and threshold $\tau_k/(2\sqrt r)$ (Lemma~\ref{lem:pooltest}). For a singleton $P=\{i\}$, we use $u=e_i$ with difference accuracy $\tau_k/5$ and add $i$ to $D_k$ if $|\widehat O^{(\ell)}_{\gamma_k}(e_i)|\ge3\tau_k/4$. Each node increments $m$ and uses the next $\delta_m$. The proof of Lemma~\ref{lem:ballphase} shows that the singleton error is strictly below $\tau_k/4$. On the joint accuracy event, completed detection finds every unresolved coordinate $i$ with $|\theta_i|\ge\tau_k$ and ensures $D_k\subseteq S$.

For each $i\in\hat S_{k+1}=\hat S_k\cup D_k$, we reconstruct $\theta_i=\langle e_i,P_\perp\theta\rangle+(\hat x_k)_i a_k$ using a shared estimate $\hat a_k$ of $a_k=\langle\hat x_k,\theta\rangle$. With $\eta=\tau_k/5$, the difference error contributes at most $5\eta/4=\tau_k/4$. Estimating $a_k$ contributes at most $(1+3\gamma_k^2)\tau_k/2$ and the series tail at most $\tau_k/(8\sqrt d)$. All coordinate errors, including those on missed entries, are at most $\tau_k$. Since $\hat S_{k+1}\subseteq S$, we have $\|\hat\theta_{k+1}-\theta\|_2\le\sqrt{s}\tau_k\le B\rho_{k+1}/4$, restoring~\eqref{eq:ball-invariant-main}.

\begin{algorithm}[htb]
\caption{\textsc{PhasedDirectionRefinement}$(T,s,\sigma,\delta)$}\label{alg:pdr}
\begin{algorithmic}[1]
\State $m\gets0$, run \textsc{InitializeBall}$(T,s,\sigma,\delta)$
\If{\textsc{BudgetExhausted}} \State stop \EndIf
\State Receive $(\hat S_0,\hat\theta_0,\hat B)$, $\rho_0\gets1/11$
\If{$\|\hat\theta_0\|_2=0$} \State commit to $e_1$ and stop searching \EndIf
\State $\hat x_0\gets\hat\theta_0/\hat B$, $\ell\gets\lceil\log_2(sd)\rceil+4$
\For{$k=0,1,2,\ldots$ while budget remains}
  \State $\rho_k\gets2^{-k}\rho_0$, $\gamma_k\gets\rho_k/8$, $\tau_k\gets\hat B\rho_k/(16\sqrt{2s})$
  \State $U_k\gets[d]\setminus\hat S_k$, $D_k\gets\emptyset$
  \If{$U_k\ne\emptyset$}
    \State Bisect $U_k$ as above to obtain $D_k$
  \EndIf
  \State $\hat S_{k+1}\gets\hat S_k\cup D_k$
  \State $m\gets m+1$, $\delta_m\gets\delta/(2m^2)$
  \State $\hat a_k\gets\mathrm{QME}(\hat x_k,\tau_k/2,\delta_m)$
  \For{$i\in\hat S_{k+1}$}
    \State $m\gets m+1$, $\delta_m\gets\delta/(2m^2)$
    \State Estimate $D_{\gamma_k}(e_i)$ at precision $\tau_k/5$ with $\delta_m$
    \State $\hat\theta_{k+1,i}\gets\widehat O^{(\ell)}_{\gamma_k}(e_i)+(\hat x_k)_i\hat a_k$
  \EndFor
  \State Set other coordinates to zero
  \If{$\|\hat\theta_{k+1}\|_2=0$} \State commit to $\hat x_k$ and stop searching \EndIf
  \State $\hat x_{k+1}\gets\hat\theta_{k+1}/\|\hat\theta_{k+1}\|_2$
\EndFor
\end{algorithmic}
\end{algorithm}

On the joint accuracy event, each phase-$k$ query incurs $O(B\rho_k^2)$ regret. Since $\gamma_k\asymp\rho_k$ and $\tau_k\asymp B\rho_k/\sqrt{s}$, the precision-dependent query cost per coordinate probe is $\tO(\sigma\sqrt s/(B\rho_k^2))$. Summing pool weights as in Theorem~\ref{thm:bisect} gives $\tO(s\sqrt d\,\sigma/(B\rho_k^2))$ for detection. The same bound covers refinement and the shared mean estimate since $s\le d$. The quadratic decrease in per-query regret offsets this cost. Including the unit-query floor gives $\tO(s\sqrt d\,\sigma+sB\rho_k^2)$ regret per phase.

Each completed phase includes a coordinate probe requiring $\Omega(\sigma4^k/B)$ queries, so at most $O(\log(2+TB/\sigma))$ phases can begin. Since $\sum_{k\ge0}\rho_k^2=O(1)$, summing the phase bounds and adding the initialization regret in~\eqref{eq:init-regret-main} gives the following result (Appendix~\ref{app:proof-sphere}).

\begin{theorem}\label{prop:horizonfree}
Under Assumptions~\ref{ass:model}--\ref{ass:oracle}, Algorithm~\ref{alg:pdr} with $\delta=\min\{1/4,T^{-2}\}$ satisfies, on both $\mathbb S^{d-1}$ and $B_2^d$, for every $T\ge1$,
\[
\begin{aligned}
\Reg(T)\le{}&Cs\sqrt d\,\sigma\log^2(2dT)\log\!\left(2+\frac{TB}{\sigma}\right)\\
&+Cs\log(2d)B\log^3(2dT),
\end{aligned}
\]
for an absolute constant $C$.
\end{theorem}

\section{Lower Bounds}\label{sec:lower}

We derive regret lower bounds in $d$ and $s$ for \emph{staged learners} under the canonical Gaussian oracle (Assumption~\ref{ass:canonical}). At each stage, classical history and private randomness determine the action and query count. The learner queries that action coherently on fresh registers with $\theta$-independent gates between calls and retains only classical measurement outcomes. Each QME call in our algorithms is one stage.

For the standard basis, \citet{Hu2026Regret} prove a lower bound even with quantum memory.

The quantum hybrid argument~\citep{BBBV1997} compares $\theta$ and $\theta'$ by replacing one oracle call at a time. The reward law alone does not specify the oracle on arbitrary inputs, so we fix the full unitary. Each replacement at $x$ changes the state by at most $O(|\langle x,\theta-\theta'\rangle|/\sigma)$. We bound how well the learner can distinguish the instances by summing these changes within stages and comparing the resulting classical histories (Appendix~\ref{app:lower}).

On the ball, $\|x_t\|_1\le\sqrt d$, so under $\theta=0$ some coordinate $i$ satisfies $\sum_{t=1}^T\E_0|x_{t,i}|\le T/\sqrt d$. Identifying the support at resolution $\varepsilon$ with probability at least $2/3$ requires distinguishing $0$ from $2\varepsilon e_i$. The hybrid argument thus gives a query lower bound of $\Omega(\sqrt d\,\sigma/\varepsilon)$ (Theorem~\ref{thm:lbball}).

To bound worst-case expected regret, we account for the loss from informative queries. On the cube, regret is additive across coordinates. Comparing instances that differ in one of $s$ unknown signs and summing over coordinates gives the lower bound $\Omega(s\min\{\sigma,T\mu\})$ for $\|\theta\|_\infty=\mu>0$ (Theorem~\ref{thm:cubereglb}). On the ball, we perturb a fixed direction along an unknown orthogonal coordinate. The original optimal action has the same mean in both instances. Probing other directions to distinguish them incurs regret on the original instance. For $s\ge2$, sufficiently large $d$ and $\mu\le\|\theta\|_2\le2\mu$, the lower bound is $\Omega(\min\{\sqrt d\,\sigma,T\mu\})$ (Theorem~\ref{thm:reglb}).

For sufficiently large $T$, the lower bounds are $\Omega(s\sigma)$ on the cube and $\Omega(\sqrt d\,\sigma)$ on the ball (Table~\ref{tab:rates}). At fixed sparsity and signal scale, they match the upper bounds in $d$ up to logarithms. A factor-$s$ gap remains in both geometries.

\section{Numerical Experiments}\label{sec:experiments}

\begin{figure*}[t]
\centering
\includegraphics[width=\textwidth]{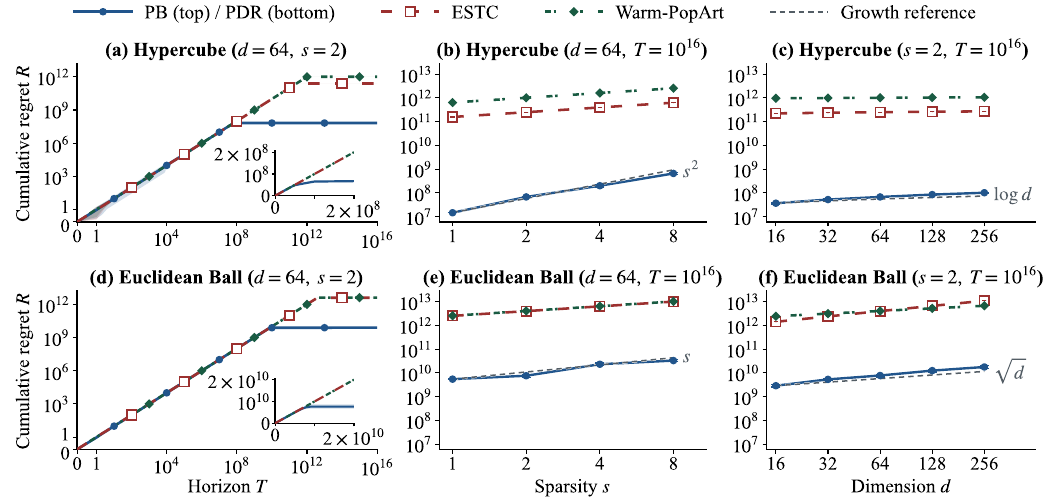}
\caption{Mean cumulative regret over 30 paired trials per setting. Bands and error bars span $\pm1$ sample standard deviation. Panels (a) and (d) track runs with a fixed budget of $10^{16}$ queries and include linear-scale insets. Panels (b), (c), (e) and (f) show terminal regret with dashed reference curves $s^2$, $\log d$, $s$ and $\sqrt d$, respectively, scaled to the first PB or PDR mean in each panel.}
\label{fig:regret-comparison}
\end{figure*}

We study how cumulative regret varies with the number of queries, sparsity and dimension. Figure~\ref{fig:regret-comparison} compares \textsc{PhasedBisection} (PB) on the hypercube and \textsc{PhasedDirectionRefinement} (PDR) on the ball with the classical policies ESTC~\citep{HLW2020} and Warm-PopArt~\citep{PopArt2022}. We separately test how gate noise affects mean estimation.

\paragraph{Protocol.} We sample $s$ coordinates uniformly without replacement, draw independent signs and randomly assign geometrically spaced magnitudes spanning a factor of two for $s>1$. Setting $\|\theta\|_1=1$ on the cube and $\|\theta\|_2=1$ on the ball fixes the optimal mean reward at one. For $\mu=x^\top\theta$, the reward $Y\in\{-2,2\}$ satisfies $\Pr(Y=2\mid x)=(\mu+2)/4$. Hence $\E[Y\mid x]=\mu$ and $\operatorname{Var}(Y\mid x)=4-\mu^2\le4$, so we set $\sigma=2$.

Within each trial, policies share an instance and receive independent feedback. At $(d,s)=(64,2)$, the three studies use independent draws within each geometry. ESTC fits a Lasso estimate after exploration. Warm-PopArt uses two exploration blocks, the first for a pilot estimate.

Our initial simulations modeled only the accuracy and query budget of Theorem~\ref{thm:qmc}. In the regret experiments, PB and PDR use quantum amplitude estimation (QAE)~\citep{Brassard2002} to estimate $\Pr(Y=2\mid x)$ and hence the reward mean. We sample from the full ideal QAE measurement distribution. The median of $R$ independent estimates with $M$ phase bins costs $R(2M-1)$ calls. For tolerances of at least $2$, we return zero without queries. Each oracle call or classical sample at $x$ costs one round and incurs $\Delta(x)$. PB and PDR use fixed $\delta=0.01$, whereas the regret bounds use horizon-dependent confidence (Appendix~\ref{app:experiments}).

\paragraph{Regret over time.} At $d=64$ and $s=2$, PB's regret plateaued after about $10^8$ queries (Figure~\ref{fig:regret-comparison}(a)). By phase 3, PB had identified the signs of all nonzero coordinates in every trial. Later probes varied only coordinates with zero coefficients and earned the optimal mean. Mean terminal regret was $6.71\times10^7$ for PB, $2.49\times10^{11}$ for ESTC and $1.01\times10^{12}$ for Warm-PopArt.

On the ball, PDR's regret continued to grow slowly after initialization (Figure~\ref{fig:regret-comparison}(d)). Initialization accounted for $96.69\%$ of PDR's mean terminal regret of $7.91\times10^9$. ESTC and Warm-PopArt incurred $3.99\times10^{12}$ and $4.05\times10^{12}$, respectively. Across seven complete refinement phases, the query count roughly quadrupled per phase while regret per query fell by a factor of four. Regret per phase thus remained nearly constant, consistent with our analysis (Figure~\ref{fig:pdr-phases}).

\paragraph{Sparsity and dimension.} At $d=64$, increasing $s$ from 1 to 8 multiplied mean terminal regret by $45.03$ for PB and $6.05$ for PDR, consistent with the stronger sparsity dependence of the cube bound.

At $s=2$, increasing $d$ from 16 to 256 raised regret by factors of $2.76$ for PB and $6.16$ for PDR. Each doubling of $d$ added nearly the same amount to PB's regret, consistent with logarithmic growth. For PDR, initialization accounted for $97.46\%$ of the increase and found the full support in all 300 runs, leaving late discovery of weak coordinates untested.

\paragraph{Circuit accuracy.} We simulated compiled QAE circuits with a single-qubit reward source (Appendix~\ref{app:circuits}). For accuracy and failure targets $(0.50,0.10)$, we used 7 qubits and 889 source calls per estimate. For $(0.25,0.01)$, we used 8 qubits and 3,825 calls. Without gate noise, all 12,000 medians met their tolerances. For the tighter targets at $\mu=-0.5$, we set the depolarizing parameters to $1\%$ per two-qubit gate and $0.1\%$ per one-qubit gate. The observed failure rate fell from $71.85\%$ for individual estimates to $28.7\%$ for medians of 15 ($574/2{,}000$), above the $1\%$ target. Misses occurred in both tails, but the median fails only if at least eight fall in the same tail. We did not measure regret under gate noise.

\paragraph{Implementation cost.} The reward simulator in Appendix~\ref{app:implementation} requires coherent seed preparation and reversible reward evaluation. Gate count, circuit depth and arithmetic precision affect whether fewer queries reduce runtime.

\section{Conclusion}\label{sec:discussion}

Our quantum algorithms for sparse linear bandits achieve polylogarithmic expected regret in $T$ without assuming a minimum signal strength or reward gap. Refining the current action reduces regret per query, offsetting the additional queries required for more precise pooled tests. For fixed sparsity and signal norm, the regret bounds grow polylogarithmically in $d$ on the hypercube and as $\sqrt d$ up to logarithmic factors on the Euclidean ball. Our staged lower bounds establish near-optimal dimension dependence in the regimes considered. Closing the factor-$s$ gap and quantifying the cost of coherent reward access remain open problems.

\section*{Acknowledgments}
This work has been supported in part by NSF grant 2128659.

\FloatBarrier

\clearpage
\section*{Technical Appendix}
\numberwithin{algorithm}{section}
\numberwithin{figure}{section}
\numberwithin{table}{section}
\numberwithin{equation}{section}

Appendix~\ref{app:notation} describes reward access, implementation and query accounting. Appendices~\ref{app:identification}--\ref{app:sphere} give the subroutines and proofs for identification, commitment and adaptive refinement. Appendix~\ref{app:lower} establishes the lower bounds. Appendix~\ref{app:extensions} discusses parameter bounds, classical comparisons and extensions. Appendices~\ref{app:experiments}--\ref{app:reproducibility} describe the numerical studies and their reproducibility.

\appendix
\section{Model, Notation and Query Conventions}\label{app:notation}

The main symbols are collected below. The bound $s$ satisfies $|S|\le s\le d$. The phased cube method uses no sparsity input, while the phased ball method receives $s$.

\begin{center}
\small
\setlength{\tabcolsep}{5pt}
\begin{tabular}{@{}lp{0.58\columnwidth}@{}}
\toprule
Symbol & Meaning \\
\midrule
$d,\ s,\ S$ & dimension; sparsity bound; $S=\supp(\theta)$ \\
$\sigma>0$ & supplied reward standard-deviation bound \\
$\varepsilon$ & support-resolution accuracy \\
$\zeta\odot\mathbf1_P$ & signed pool on the block $P$ \\
$\Delta_\theta(x)$ & instantaneous regret of action $x$ \\
$\hat S,\ \hat\theta$ & detected support and parameter estimate \\
$\hat x$ & certified signs (cube) or normalized direction (ball) \\
$M$ & unresolved mass $\sum_{i\notin\hat S}|\theta_i|$ on the cube \\
$\rho(P)$ & pool scale: $1$ (cube), $|P|^{-1/2}$ (ball) \\
$B,\ \hat B$ & ball signal norm $\|\theta\|_2$ and its estimate \\
$\rho_k=2^{-k}/11$ & angular scale in ball phase $k$ \\
$\gamma_k=\rho_k/8$ & ball probe amplitude \\
$\tau_k$ & ball coordinate threshold $\hat B\rho_k/(16\sqrt{2s})$ \\
$c$ & overlap $\langle\hat x,u\rangle$ \\
$P_\perp$ & projection $I-\hat x\hat x^\top$ \\
$\delta_m$ & failure budget for statistical operation $m$ \\
$\Cq$ & fixed-budget QME cost constant \\
\bottomrule
\end{tabular}
\end{center}

For an action $x$, set $\Delta_\theta(x)=\max_{z\in\cA}\langle z,\theta\rangle-\langle x,\theta\rangle$. A run has random cumulative regret
\[
Z_T=\sum_{t=1}^T\Delta_\theta(x_t),
\qquad \Reg(T)=\E_\theta Z_T.
\]
All actions lie in the stated action set on every path, including estimation failures. Therefore $0\le Z_T\le2T\|\theta\|_1$ on the cube and $0\le Z_T\le2TB$ on the ball.

We use
\[
\begin{gathered}
L_T=\log(2dT),\qquad \lambda_d=\log(2d),\\
\delta_T=\min\{1/4,T^{-2}\}.
\end{gathered}
\]
These positive logarithms apply to the explicit upper inequalities as well as their asymptotic versions. The exact bases and ceilings displayed in algorithms retain their usual meanings. In the single-commit comparisons, $L$ denotes the separate squared confidence logarithm defined in Appendix~\ref{app:singlecommit}.

\subsection{Fixed-budget mean estimation}\label{app:qme-conventions}
\begin{remark}\label{rem:qmcpre}
The mean-estimation primitive in Theorem~\ref{thm:qmc} follows from \citet[Theorem~1.1]{KO2023}. Set $n=\lceil\max\{1,\sigma/\varepsilon\}\rceil$. A constant-success estimate uses $O(n)$ coherent calls and has error at most $\sigma/n\le\varepsilon$. Independent repetition and a median reduce the failure probability to $\alpha$, using $O(\log(1/\alpha))$ repetitions. Fix an absolute $\Cq$ large enough to cover these constants, and pad each invocation at its requested action so that it consumes exactly
\[
q(\varepsilon,\alpha)=\left\lceil
\Cq\max\left\{1,\frac\sigma\varepsilon\right\}
\log\frac1\alpha\right\rceil
\]
oracle calls. Every forward, inverse, controlled and padded call consumes one bandit round and incurs $\Delta_\theta(x)$ at that action. This deterministic convention is used both to upper-bound phase cost and to lower-bound the time required to complete successively finer phases.

The primitive acts separately at each classically chosen action. Each stage has access to the reward synthesizer and its inverse and controlled operations. The query guarantee is distinct from the resources needed to construct that source. Related estimators and their assumptions are discussed by \citet{Montanaro2015} and \citet{Hamoudi2021}.
\end{remark}

\subsection{Implementing a reward oracle}\label{app:implementation}

Suppose a simulator generates the reward for a classically chosen action $x$ from a random seed $\omega$ with law $p_x$. The learner can query the simulator without knowing its mean. For Assumption~\ref{ass:oracle}, the source must prepare the seed coherently and evaluate the reward reversibly. First prepare
\[
 A_x|0\rangle=\sum_\omega\sqrt{p_x(\omega)}\,|\omega\rangle.
\]
Uniform random bits require one Hadamard gate per bit. A nonuniform law requires a state preparation circuit or a reversible transformation of uniform bits. In the latter case, the original bits can serve as the seed.

Let $F_x$ compute the encoded reward $y=y_x(\omega)$ and temporary data $g=g_x(\omega)$ in a work register. Copy the reward bits into a clean output register with controlled bit flips, then apply $F_x^\dagger$ to the seed and work registers. For each basis seed the three steps act as
\[
\begin{aligned}
 |\omega\rangle|0\rangle|0\rangle
 &\longmapsto|\omega\rangle|g,y\rangle|0\rangle\\
 &\longmapsto|\omega\rangle|g,y\rangle|y\rangle\\
 &\longmapsto|\omega\rangle|0\rangle|y\rangle.
\end{aligned}
\]
By linearity, combining these steps with $A_x$ gives $U_x$ with clean workspace. Reversing the circuit gives $U_x^\dagger$. Controlling its gates gives controlled access when the source supports those controls. A stream of measured samples alone supplies neither operation.

For each classical sample, the simulator draws $\omega\sim p_x$ and evaluates $y_x(\omega)$ once. In this construction, one call to $U_x$ requires coherent seed preparation, one application each of $F_x$ and $F_x^\dagger$, and one controlled bit flip per output bit. Gate count, ancillary qubits and circuit depth therefore depend on the simulator, arithmetic precision and implementation of the controls. Rounding each reward within $b$ shifts the mean by at most $b$. For $b<\varepsilon$, one can reserve $b$ for this bias and request statistical accuracy $\varepsilon-b$ using a valid variance bound for the rounded rewards. The theorems assume the stated source exactly. A runtime estimate also requires the costs of implementing each call and the gates between calls.

\paragraph{Portfolio selection.}
Online portfolio selection motivates a simulator of asset returns~\citep{LiHoi2014}. Consider a stationary simulator of one-period excess returns $R(\omega)\in\R^d$. A signed exposure vector $x$ earns
\[
 y_x(\omega)=x^\top R(\omega),\qquad \theta=\E R(\omega).
\]
Componentwise exposure limits give the cube after rescaling. A bound on total Euclidean exposure gives the ball. With $\Sigma=\operatorname{Cov}(R)$, the assumptions require $|\supp(\theta)|\le s$ and $\sup_{x\in\cA}x^\top\Sigma x\le\sigma^2$. The simulator can compute returns and their inner product with $x$ reversibly from the seed and erase the intermediate returns after copying the score. The usual long-only simplex has different geometry, and observing a live market does not provide coherent simulator access.

\paragraph{Quantum-generated rewards.}
An observable with operator norm at most one has a bounded outcome and a mean linear in its coefficients~\citep[Lemma~16]{LHT2022}. For a fixed state $\rho$ and Hermitian observables $O_j$, let
\[
\begin{aligned}
 O(x)&=\sum_{j=1}^d x_j O_j,\qquad
 \theta_j=\operatorname{Tr}(\rho O_j),\\
 \operatorname{Tr}(\rho O(x))&=\langle x,\theta\rangle.
\end{aligned}
\]
For a concrete source, take commuting $O_j$ with a known common eigenbasis and a preparation circuit for a pure state with amplitudes $\sqrt{p(\omega)}$ in that basis. The circuit can reversibly compute the eigenvalues $o_j(\omega)$ from the basis label and write $\sum_j x_j o_j(\omega)$ into the reward register before uncomputing its work. This construction requires the preparation circuit, its inverse and the corresponding controls. The mean vector must be sparse and the reward variance uniformly bounded over the chosen cube or ball, as in Assumption~\ref{ass:model}. Experimental quantum control provides a related motivation~\citep{Baum2021}. General control parameters can affect the state nonlinearly, so an application must justify the linear mean separately. Both examples illustrate access assumptions. Appendix~\ref{app:circuits} tests a binary reward source.

\subsection{Confidence and horizon truncation}
For the phased methods, set $m=0$ once at the start of the full algorithm and assign its $m$-th statistical operation the budget $\delta_m=\delta_T/(2m^2)$. Each new search starts with a new queue, while $m$ continues from its current value through initialization and all subsequent refinement phases. A pool test divides its assigned budget among fresh sign repetitions and QME calls; a coordinate or incumbent estimate uses the assigned budget directly. Then
\[
\sum_{m\ge1}\delta_m=\frac{\pi^2}{12}\delta_T<\delta_T.
\]
The operation's conditional guarantee holds for every history that schedules it. A union bound therefore applies to adaptive calls without knowing their eventual number in advance. For analysis one may couple the run to a continuation using the same scheduler and fresh randomness after the horizon, and define the good event over all operations in that continuation. The actual algorithm remains its finite-budget prefix; only executed queries incur regret.

An invocation executes its prescribed query budget, or the remaining prefix if fewer than that many rounds remain. An interrupted invocation returns no estimate. All enclosing procedures immediately return \textsc{BudgetExhausted}; no partial output is used to update a certificate or normalize a vector. The estimates used on the good event have nonzero norm whenever normalization is called. To define the algorithm on every failure path, a zero candidate at initial normalization is replaced by the fixed action $e_1$ for all remaining rounds; a zero candidate during refinement retains the preceding unit incumbent for all remaining rounds. These observable guards are not tests of whether $\theta=0$.

For completed statistical operations $m\le T$, and the next in-progress operation has $m\le T+1$. Consequently $\log(1/\delta_m)=O(L_T)$. Full-stage envelopes used to bound an executed prefix have at most polynomially many additional operations in $d$ and satisfy the same logarithmic bound. The case $T=1$ is covered by the all-path bounds $2\|\theta\|_1$ and $2B$; for $T\ge2$, $\delta_T=T^{-2}$ agrees with the original schedule.

\FloatBarrier

\section{Signed-Pool Identification}\label{app:identification}
\suppressfloats[t]

Algorithms~\ref{alg:test} and~\ref{alg:bisect} are stated in Section~\ref{sec:detect} of the main paper. The learner selects pools by classical binary splitting. QME reduces the cost of resolving each noisy test. Quantum combinatorial group testing~\citep{AM2014,Belovs2015} instead permits coherent Boolean OR queries over subsets.

\begin{proof}[Proof of Lemma~\ref{lem:signanti}]
Choose $j\in\arg\max_{i\in P}|\theta_i|$ and condition on $\zeta_{-j}$. Writing $R=\sum_{i\in P\setminus\{j\}}\zeta_i\theta_i$, the sum is either $R+\theta_j$ or $R-\theta_j$, each with probability $1/2$. Since
\[
 2a_P=|(R+\theta_j)-(R-\theta_j)|\le |R+\theta_j|+|R-\theta_j|,
\]
at least one value has magnitude at least $a_P$. Averaging over the remaining signs proves the claim.
\end{proof}

\begin{lemma}\label{lem:test}
For a nonempty pool $P$, resolution $\varepsilon>0$ and $\alpha\in(0,1)$, Algorithm~\ref{alg:test} has the following joint guarantee with probability at least $1-\alpha$: a \textsc{NonEmpty} answer implies $P\cap S\ne\emptyset$, and an \textsc{Empty} answer implies $\max_{i\in P}|\theta_i|\le\varepsilon$. With $R=\lceil\log_2(2/\alpha)\rceil$, its exact round count is
\[
N_{\rm test}=R\left\lceil\Cq\max\left\{1,\frac{4\sigma}{\rho(P)\varepsilon}\right\}\log\frac{2R}{\alpha}\right\rceil,
\]
which is $O(\max\{1,\sigma/(\rho(P)\varepsilon)\}\log^2(2/\alpha))$.
\end{lemma}
\begin{proof}
Let $Z_r=\sum_{i\in P}\zeta_i^{(r)}\theta_i$. With probability at least $1-\alpha/2$, all QME outputs satisfy $|\hat\mu_r-\rho Z_r|\le\rho\varepsilon/4$. On this event, a firing estimate implies $|Z_r|>\varepsilon/4$, and hence a support element in $P$.

If $\max_{i\in P}|\theta_i|>\varepsilon$, Lemma~\ref{lem:signanti} gives $|Z_r|>\varepsilon$ with probability at least $1/2$ independently at each repetition. The probability that all $R$ sign draws miss is at most $2^{-R}\le\alpha/2$. A witnessing sign draw and accurate estimate force $|\hat\mu_r|>\rho\varepsilon/2$. Combining the two failure events proves the assertion. The displayed cost follows by substituting the requested precision and confidence into $q$.
\end{proof}

Algorithm~\ref{alg:bisect} starts its counter at zero. The phased algorithms reuse its search recursion and continue the counter as specified in Appendix~\ref{app:notation}. The completed-output guarantee applies when the recursion finishes; an interrupted request follows the same appendix's horizon-truncation rule.

\subsection{Proof of Theorem~\ref{thm:bisect}}\label{app:proof-bisect}
On the joint good event, each firing internal pool contains a nonzero coordinate. At any depth the pools are disjoint, so at most $s$ can fire, as in the binary-splitting argument of \citet{Hwang1972}. At depth $j\ge1$ the algorithm therefore tests at most $\min(2^j,2s)$ nodes, including singletons. A balanced tree has depth at most $\lceil\log_2 d\rceil$. Counting the root, the total number of operations is at most
\[
 M=1+2s\lceil\log_2d\rceil,
\]
which implies part~(c). Confidence is allocated before using this bound, so the algorithm itself needs no knowledge of $s$.

At a recorded singleton, $|\hat\theta_i|>\varepsilon/2$ and $|\hat\theta_i-\theta_i|\le\varepsilon/4$. Thus $\theta_i\ne0$, the stored sign is correct and the stated estimation error holds. If a coordinate is absent from the output, either an ancestor pool was discarded, giving $|\theta_i|\le\varepsilon$, or its singleton estimate failed the threshold, giving $|\theta_i|\le3\varepsilon/4$. This proves the soundness and completeness parts.

For arbitrary scales, let $\rho_j$ be the smallest action scale at a visited depth $j$. A singleton has scale one and costs at most $C\max\{1,\sigma/\varepsilon\}\log(4M/\delta)$ queries, since the standalone Algorithm~\ref{alg:bisect} starts at $m=0$ and uses $m\le M$ on the good event. Lemma~\ref{lem:test} gives an envelope for internal nodes that also covers this singleton cost. Summing once over visited depths gives
\[
\begin{aligned}
N(\varepsilon)\le{}&C\log^2\!\left(\frac{4M}{\delta}\right)
\sum_j\min(2^j,2s)
\max\left\{1,\frac\sigma{\rho_j\varepsilon}\right\}.
\end{aligned}
\]
On the cube all scales equal one, giving $O(s\lambda_d)$ tests with the same precision factor. On the ball a depth-$j$ pool has at most $\lceil d2^{-j}\rceil$ coordinates. Splitting the level sum at $j_\star=\lceil\log_2(2s)\rceil$ yields
\[
\begin{aligned}
\sum_j\min(2^j,2s)\sqrt{d2^{-j}}
&\le\sqrt d\sum_{j\le j_\star}2^{j/2}
 +2s\sqrt d\sum_{j>j_\star}2^{-j/2}\\
&=O(\sqrt{sd}).
\end{aligned}
\]
Because $d2^{-j}\ge1/2$ at every used depth, replacing $d2^{-j}$ by its ceiling changes the level sum by at most an absolute factor. For $\varepsilon\le\sigma$, the precision factors dominate the query floors and yield the two bounds in Theorem~\ref{thm:bisect}. The arbitrary-scale display retains the floors needed in the later regret proofs. When a search continues the full algorithm's counter, the same tree sum applies with the confidence logarithm bounded as in Appendix~\ref{app:notation}.

\section{Identification Followed by a Single Commit}\label{app:singlecommit}

This section separates the cost of finding a support from the cost of repeatedly improving the action. A component margin permits a one-time search at that scale. Without a margin, a single exploration--commit split balances identification cost against the error left for the rest of the horizon.

\begin{corollary}\label{cor:margin}
Let $\{-1,0,1\}^d\subseteq\cA\subseteq[-1,1]^d$ and suppose $\min_{i\in S}|\theta_i|\ge\thmin>0$. For $T\ge2$, run Algorithm~\ref{alg:bisect} with $\varepsilon=\thmin/2$ and $\delta=1/T$, then commit to $\hat x=\sum_{i\in\hat S}\sign(\hat\theta_i)e_i$ forever. Then
\[
\begin{aligned}
L_{\rm margin}&:=\log^2\bigl(4sT\log(2d)\bigr),\\
\Reg(T)&=O\!\left(
\|\theta\|_1s\lambda_d\,L_{\rm margin}
\max\left\{1,\frac{\sigma}{\thmin}\right\}
\right).
\end{aligned}
\]
\end{corollary}

\begin{proof}
On the good event of Theorem~\ref{thm:bisect}, completeness with $\varepsilon=\thmin/2<\thmin$ forces $S\subseteq\hat S$, while soundness gives $\hat S\subseteq S$ and the correct signs. Because $\{-1,0,1\}^d\subseteq\cA\subseteq[-1,1]^d$, the vector $\hat x=\sign(\theta)$ on $S$ is feasible and attains the optimal value $\|\theta\|_1$; hence the post-commit regret is zero. Each exploration round has regret at most $2\|\theta\|_1$, and the arbitrary-scale bound in the proof of Theorem~\ref{thm:bisect} gives
\[
N(\thmin/2)
=O\!\left(
s\lambda_d\,L_{\rm margin}
\max\left\{1,\frac{\sigma}{\thmin}\right\}
\right).
\]
The failure event contributes at most $\delta T\cdot2\|\theta\|_1=2\|\theta\|_1$, which is absorbed by the display.
\end{proof}

Algorithm~\ref{alg:etc} uses $T\ge2$, $s$, $\sigma$, and a supplied norm bound $B_1\ge\|\theta\|_1$ on the cube or $\|\theta\|_2\le B_2\le\kappa\|\theta\|_2$ on the sphere, where $\kappa\ge1$ is fixed. A zero norm bound certifies $\theta=0$, in which case any feasible action has zero regret and the search is unnecessary. The tuning constant $C$ upper-bounds the absolute constants in the identification costs below.

\begin{algorithm}[ht]
\caption{\textsc{ExploreThenCommit} (single commit, gap-free)} \label{alg:etc}
\begin{algorithmic}[1]
\State set resolution
$\varepsilon^\star\gets\sqrt{2B_1 C\sigma L\lambda_d/T}$ (cube) \ or \
$\bigl(B_2^2 C\sqrt{sd}\,\sigma L/(2Ts)\bigr)^{1/3}$ (sphere)
\State $(\hat S,\hat\theta_{\hat S})\gets\textsc{SignedPoolBisection}(\varepsilon^\star,\ \delta{=}1/T)$ \Comment{Algorithm~\ref{alg:bisect}}
\If{$\{-1,0,1\}^d\subseteq\cA\subseteq[-1,1]^d$}
  \State $\hat x\gets\sum_{i\in\hat S}\sign(\hat\theta_i)\,e_i$
\Else
  \State $\hat\theta\gets$ zero-extension of $\hat\theta_{\hat S}$;\quad $\hat x\gets\hat\theta/\|\hat\theta\|_2$ (any unit action if $\hat\theta=0$)
\EndIf
\State play $\hat x$ for all remaining rounds
\end{algorithmic}
\end{algorithm}

For the remaining single-commit results, $L:=\log_2^2(4sT\log(2d))$ denotes the squared-logarithmic factor carried by the per-test confidence schedule (Lemma~\ref{lem:test}). The constants for the sphere may depend on $\kappa$. The phased ball method obtains its norm estimate through initialization.

The query convention of Appendix~\ref{app:notation} produces unit-query floors of order $B_1s\lambda_d\,L$ for the cube and $B_2s\lambda_d\,L$ for the sphere. Their horizon dependence enters only through $L$. We retain these floors in the all-regime statements below. The simpler horizon-dependent rates apply in regimes where these floors are dominated by the remaining terms.

\begin{theorem}\label{thm:gfcube}
Let $\{-1,0,1\}^d\subseteq\cA\subseteq[-1,1]^d$. Running Algorithm~\ref{alg:bisect} at $\varepsilon^\star=\sqrt{2B_1 C\sigma L\lambda_d/T}$ and committing to $\hat x=\sum_{i\in\hat S}\sign(\hat\theta_i)e_i$ yields
\[
\begin{aligned}
\Reg(T)\;&=\;O\!\Bigl(s\sqrt{\,B_1\,\sigma\,T\,L\lambda_d\,}
+B_1s\lambda_d\,L\Bigr)\\
&=\;\tO\!\bigl(s^{3/2}\sqrt{\sigma T\lambda_d}+s^2\bigr)
\quad\text{when }B_1\le s.
\end{aligned}
\]
In particular, if
$\sigma T\ge B_1L\lambda_d$, then this floor is absorbed by the first term and
\[
\Reg(T)=O\!\left(s\sqrt{B_1\sigma T\,L\lambda_d}\right)
=\tO\!\left(s\sqrt{B_1\sigma T\lambda_d}\right),
\]
which isolates the cube baseline's horizon-dependent rate.
\end{theorem}

\begin{theorem}\label{thm:gfsphere}
Suppose $\theta\neq0$ and $\|\theta\|_2\le B_2\le\kappa\|\theta\|_2$ for a fixed absolute $\kappa\ge1$. On $\cA=\mathbb{S}^{d-1}$, run Algorithm~\ref{alg:bisect} at $\varepsilon^\star=\bigl(B_2^2\,C\sqrt{sd}\,\sigma L/(2Ts)\bigr)^{1/3}$, set $\hat\theta$ to the output extended by zeros, and commit to $\hat x=\hat\theta/\|\hat\theta\|_2$ (an arbitrary action if $\hat\theta=0$). Then
\[
\begin{aligned}
\Reg(T)\;=\;&O\!\Bigl(s^{2/3}\,d^{1/3}\,\bigl(\sigma^2\,B_2\bigr)^{1/3}\,T^{1/3}\, L^{2/3}\Bigr)\\
&+O\!\bigl(s\sqrt{d}\,\sigma L+B_2s\lambda_d\,L\bigr),
\end{aligned}
\]
where the constants may depend on $\kappa$. For $\theta=0$, the regret is identically zero.
The first two terms describe the noise-dependent exploration--commit tradeoff.
In particular, for $B_2=\Theta(\|\theta\|_2)$,
\[
\begin{aligned}
\Reg(T)=\tO\!\bigl(&
s^{2/3}d^{1/3}(\sigma^2\|\theta\|_2)^{1/3}T^{1/3}\\
&+s\sqrt{d}\,\sigma+s\|\theta\|_2\bigr).
\end{aligned}
\]
\end{theorem}

\begin{lemma}\label{lem:smooth}
Let $\theta\neq0$ and $\hat\theta\in\R^d$ satisfy $\hat\delta\coloneqq\|\hat\theta-\theta\|_2\le\|\theta\|_2/2$, and let $\hat x=\hat\theta/\|\hat\theta\|_2\in\mathbb{S}^{d-1}$. Then
\[
\|\theta\|_2-\langle\hat x,\theta\rangle \;=\;\frac{\hat\delta^2-\bigl(\|\theta\|_2-\|\hat\theta\|_2\bigr)^2}{2\|\hat\theta\|_2} \;\le\;\frac{\hat\delta^2}{\|\theta\|_2}.
\]
\end{lemma}

\begin{proof}
From $\hat\delta^2=\|\hat\theta\|^2+\|\theta\|^2-2\langle\hat\theta,\theta\rangle$,
\[
\begin{aligned}
\|\theta\|-\frac{\langle\hat\theta,\theta\rangle}{\|\hat\theta\|} &=\frac{2\|\theta\|\|\hat\theta\|-\|\hat\theta\|^2-\|\theta\|^2+\hat\delta^2} {2\|\hat\theta\|}\\ &=\frac{\hat\delta^2-(\|\theta\|-\|\hat\theta\|)^2}{2\|\hat\theta\|} \le\frac{\hat\delta^2}{2\|\hat\theta\|},
\end{aligned}
\]
and $\|\hat\theta\|\ge\|\theta\|-\hat\delta\ge\|\theta\|/2$.
\end{proof}

\subsection{Proof of Theorem~\ref{thm:gfcube}}\label{app:proof-gfcube}
Let $H_1=Cs\lambda_d\,L$. The arbitrary-scale form of Theorem~\ref{thm:bisect} gives
\[
N(\varepsilon)\le H_1\left(1+\frac{\sigma}{\varepsilon}\right).
\]
On the good event, the committed signs are correct, and completeness gives
\[
\|\theta\|_1-\langle\hat x,\theta\rangle
=\sum_{i\notin\hat S}|\theta_i|
\le s\varepsilon .
\]
Each exploration round has regret at most $2B_1$, while the failure event contributes at most $2B_1$. Consequently,
\[
\Reg(T)
\le 2B_1H_1+\frac{A}{\varepsilon}+Ts\varepsilon+2B_1,
\qquad
A:=2B_1H_1\sigma.
\]
If exploration exhausts the horizon before committing, then its planned round bound exceeds $T$, so the term $2B_1N(\varepsilon)$ already dominates the trivial regret bound $2B_1T$; thus the same display remains valid. The last two resolution-dependent terms are minimized at
\[
\begin{aligned}
\varepsilon^\star
&=\sqrt{\frac{A}{Ts}}
=\sqrt{\frac{2B_1C\sigma L\lambda_d}{T}},\\
\frac{A}{\varepsilon^\star}+Ts\varepsilon^\star
&=2\sqrt{ATs}.
\end{aligned}
\]
Substitution yields the claimed horizon-dependent term, while $2B_1H_1+2B_1$ gives the fixed-query floor.

\subsection{Proof of Theorem~\ref{thm:gfsphere}}\label{app:proof-gfsphere}
Write $B=\|\theta\|_2>0$, $H_2=C\sqrt{sd}\,\sigma L$, and $F_2=Cs\lambda_d\,L$. The arbitrary-scale bisection bound is
\[
N(\varepsilon)\le F_2+\frac{H_2}{\varepsilon}.
\]
On the good event, soundness and completeness give
\[
\begin{aligned}
\hat\delta^2=\|\hat\theta-\theta\|_2^2 &=\sum_{i\in\hat S}(\hat\theta_i-\theta_i)^2+\sum_{i\in S\setminus\hat S}\theta_i^2\\ &\le s\,(\varepsilon/4)^2+s\,\varepsilon^2\le 2s\varepsilon^2, \quad\text{so } \hat\delta\le\sqrt{2s}\,\varepsilon .
\end{aligned}
\]
Set
\[
\varepsilon^\star
=\left(\frac{B_2^2H_2}{2Ts}\right)^{1/3}.
\]

\emph{Case A: $\sqrt{2s}\,\varepsilon^\star\le B/2$.}
Lemma~\ref{lem:smooth} bounds the per-round commit regret by $2s\varepsilon^{\star2}/B$. Exploration costs at most $2B$ per round, and the failure event contributes at most $2B$. Hence
\[
\Reg(T)
\le 2BF_2+\frac{2BH_2}{\varepsilon^\star}
+\frac{2Ts}{B}\varepsilon^{\star2}+2B.
\]
The same inequality covers a horizon ending before exploration finishes, because the observed prefix has no more regret than its full exploration envelope. Substituting $\varepsilon^\star$ into the two resolution-dependent terms gives a constant multiple of
\[
H_2^{2/3}(Ts)^{1/3}
\left(\frac{B}{B_2^{2/3}}+\frac{B_2^{4/3}}{B}\right).
\]
Because $B\le B_2\le\kappa B$, the parenthesis is at most $(1+\kappa)B_2^{1/3}$. Expanding $H_2^{2/3}(Ts)^{1/3}$ yields
\[
O_\kappa\!\left(
s^{2/3}d^{1/3}(\sigma^2B_2)^{1/3}
T^{1/3}L^{2/3}
\right).
\]
The remaining terms are $O(B_2s\lambda_d\,L)$.

\emph{Case B: $\sqrt{2s}\,\varepsilon^\star>B/2$.}
The trivial bound is $\Reg(T)\le2BT$. Cubing the case condition and substituting the definition of $\varepsilon^\star$ gives
\[
B^3
<\bigl(2\sqrt{2s}\,\varepsilon^\star\bigr)^3
=\frac{8\sqrt2\,s^{1/2}B_2^2H_2}{T}.
\]
Therefore,
\[
BT
<8\sqrt2\,s^{1/2}H_2\left(\frac{B_2}{B}\right)^2
=O_\kappa(s\sqrt d\,\sigma L),
\]
which is the first additive term in the theorem. This completes both cases.

\section{Hypercube Probes, Invariant and Regret}\label{app:hypercube}

The following subroutines implement the symmetric probes of Lemma~\ref{lem:cubeprobe}.

\begin{algorithm}[ht]
\caption{\textsc{EstimatePoolTest}$(\hat x,P,\tau,\delta')$} \label{alg:cubetest}
\begin{algorithmic}[1]
\State $R\gets\lceil\log_2(2/\delta')\rceil$
\For{$r=1,\dots,R$}
  \State draw $\zeta^{(r)}\sim\mathrm{Unif}\{\pm1\}^P$;\quad $v_r\gets\zeta^{(r)}\odot\mathbf{1}_P$
  \State $\hat\mu^+_r\gets\mathrm{QME}(\hat x+v_r,\ \tau/8,\ \delta'/(4R))$;\quad $\hat\mu^-_r\gets\mathrm{QME}(\hat x-v_r,\ \tau/8,\ \delta'/(4R))$
  \State $\widehat Z_r\gets(\hat\mu^+_r-\hat\mu^-_r)/2$
\EndFor
\State \Return \textsc{NonEmpty} if $\max_r|\widehat Z_r|>\tau/2$, else \textsc{Empty}
\end{algorithmic}
\end{algorithm}

\begin{algorithm}[ht]
\caption{\textsc{CoordEstimate}$(\hat x,i,\tau,\delta')$} \label{alg:cubecoord}
\begin{algorithmic}[1]
\State $\hat\mu^+\gets\mathrm{QME}(\hat x+e_i,\ \tau/8,\ \delta'/2)$;\quad $\hat\mu^-\gets\mathrm{QME}(\hat x-e_i,\ \tau/8,\ \delta'/2)$
\State \Return $\hat\theta_i\gets(\hat\mu^+-\hat\mu^-)/2$
\end{algorithmic}
\end{algorithm}

\begin{lemma}\label{lem:cubetest}
Fix a current estimate $(\hat S,\hat x)$ with correct sign certificates, a nonempty pool $P\subseteq U$, a threshold $\tau>0$, and $\delta'\in(0,1)$. With probability at least $1-\delta'$, a call to \textsc{EstimatePoolTest} satisfies:
\begin{enumerate}[label=(\roman*),itemsep=1pt]
\item if \textsc{EstimatePoolTest} (Algorithm~\ref{alg:cubetest}) returns \textsc{NonEmpty}, then $P\cap S\neq\emptyset$;
\item if it returns \textsc{Empty}, then $\max_{i\in P}|\theta_i|<\tau$;
\end{enumerate}
For any $i\in U$, a separate call to \textsc{CoordEstimate} (Algorithm~\ref{alg:cubecoord}) returns an estimate satisfying $|\hat\theta_i-\theta_i|\le\tau/8$ with probability at least $1-\delta'$. Every round played is an action $\hat x\pm v$ with $\Delta\le2M$ (Lemma~\ref{lem:cubeprobe}). The exact fixed-budget round counts are
\[
\begin{aligned}
N_{\mathrm{test}}
&=2R\left\lceil
\Cq\max\left\{1,\frac{8\sigma}{\tau}\right\}
\log\frac{4R}{\delta'}
\right\rceil,\\
N_{\mathrm{coord}}
&=2\left\lceil
\Cq\max\left\{1,\frac{8\sigma}{\tau}\right\}
\log\frac{2}{\delta'}
\right\rceil.
\end{aligned}
\]
Thus $N_{\mathrm{test}}=O((1+\sigma/\tau)\log^2(2/\delta'))$ and $N_{\mathrm{coord}}=O((1+\sigma/\tau)\log(2/\delta'))$.
\end{lemma}

\begin{proof}
For the pool test, let $\mathcal{E}_{\mathrm{qme}}$ be the event that all $2R$ QME calls meet their accuracy; its failure probability is at most $2R\cdot\delta'/(4R)=\delta'/2$. On $\mathcal{E}_{\mathrm{qme}}$, since $\langle\hat x+v_r,\theta\rangle-\langle\hat x-v_r,\theta\rangle=2Z_r$ with $Z_r=\sum_{i\in P}\zeta^{(r)}_i\theta_i$ (Lemma~\ref{lem:cubeprobe}), we have $|\widehat Z_r-Z_r|\le\tau/8$ for every $r$; note this identity holds for any $\hat x$, so the statistical guarantees do not presuppose certificate correctness.

(i) \textsc{NonEmpty} forces some $|\widehat Z_r|>\tau/2$, hence $|Z_r|>3\tau/8>0$; a signed sum of $\{\theta_i\}_{i\in P}$ can be nonzero only if $P\cap S\neq\emptyset$.

(ii) Suppose $\max_{i\in P}|\theta_i|\ge\tau$. By Lemma~\ref{lem:signanti} each repetition independently has $|Z_r|\ge\max_{i\in P}|\theta_i|\ge\tau$ with probability at least $1/2$; on that event $|\widehat Z_r|\ge\tau-\tau/8>\tau/2$ and the test fires. All $R$ repetitions miss with probability at most $2^{-R}\le\delta'/2$; a union bound with $\mathcal{E}_{\mathrm{qme}}^c$ gives (ii) in contrapositive form.

For a separate call to \textsc{CoordEstimate}, the two QME failures have total probability at most $\delta'$, and the same difference identity with $v=e_i$ gives $|\hat\theta_i-\theta_i|\le\tau/8$. The exact round counts follow by substituting the respective accuracies and confidence levels into Theorem~\ref{thm:qmc}.
\end{proof}

\begin{remark}\label{rem:noisescale}
The cost of the initial noise-scale search is treated separately in the proof of Theorem~\ref{thm:cube} below.
\end{remark}

\begin{lemma}\label{lem:cubeinv}
Run \textsc{PhasedBisection}$(T,\sigma,\delta)$ and let $\mathcal{E}$ be the event that every completed operation meets the guarantee of Lemma~\ref{lem:cubetest}. Then $\Prob(\mathcal{E})\ge1-\delta$, and on $\mathcal{E}$, for every phase $k$:
\begin{enumerate}[label=(\alph*),itemsep=1pt]
\item at all times $\hat S\subseteq S$ and $\hat x_i=\sign(\theta_i)$ for every $i\in\hat S$; certificates are never revised;
\item upon completion of phase $k$, every $i$ with $|\theta_i|\ge\tau_k$ lies in $\hat S$;
\item phase $k$ executes at most $1+2s\lceil\log_2 d\rceil$ operations,
\item throughout phase $k$, $M\le\|\theta\|_1$, and moreover $M\le s\,\tau_{k-1}=2s\,\tau_k$ for $k\ge1$.
\end{enumerate}
\end{lemma}

\begin{proof}
The adaptive union-bound argument of Appendix~\ref{app:notation}, with total failure budget $\delta$, gives $\Prob(\mathcal{E}^c)\le\sum_{m\ge1}\delta/(2m^2)<\delta$ before any tree-count bound is used. Thus the confidence allocation requires no prior knowledge of $s$.

(a) At singleton $\{i\}$ in phase $k$, the algorithm writes a certificate only when $|\hat\theta_i|>3\tau_k/4$. Since $|\hat\theta_i-\theta_i|\le\tau_k/8$, we have $|\theta_i|>5\tau_k/8>|\hat\theta_i-\theta_i|$. Hence $i\in S$ and the recorded sign is correct. Certificates are only ever added.

(b) Fix $i$ with $|\theta_i|\ge\tau_k$ and $i\notin\hat S$ at the start of phase $k$. Every pool of the phase-$k$ tree containing $i$ has $\max_{j\in P}|\theta_j|\ge\tau_k$, so on $\mathcal{E}$ it cannot return \textsc{Empty} (Lemma~\ref{lem:cubetest}(ii)); the branch containing $i$ is therefore split down to the singleton $\{i\}$, where $|\hat\theta_i|\ge|\theta_i|-\tau_k/8\ge7\tau_k/8>3\tau_k/4$ and $i$ is certified. Branches are disjoint, so no other branch contains $i$.

(c) On $\mathcal{E}$, a firing pool contains a support element by Lemma~\ref{lem:cubetest}(i). At most $s$ disjoint pools can fire at any depth, so the next depth contains at most $2s$ tested nodes, including singletons. This counts leaves even when they occur at different depths. For example, a block of size three can split into a singleton and an active pair whose two children are both tested. The root and the at most $\lceil\log_2 d\rceil$ further depths contribute at most $1+2s\lceil\log_2 d\rceil$ operations in total, which implies~(c).

(d) $M\le\|\theta\|_1$ always. For $k\ge1$: at the start of phase $k$, every $i\in S\setminus\hat S$ has $|\theta_i|<\tau_{k-1}$ by (b) for phase $k-1$, and $|S\setminus\hat S|\le s$, so $M<s\tau_{k-1}$; within the phase $M$ only decreases, since $\hat S$ only grows and certificates are correct by (a).
\end{proof}

\subsection{Proof of Theorem~\ref{thm:cube}}\label{app:proof-hypercube}
\begin{proof}
The one-round case follows from $Z_1\le2\|\theta\|_1$ and the positive logarithms in Appendix~\ref{app:notation}. For $T\ge2$, set $\delta=\delta_T=T^{-2}$.
On $\mathcal{E}$ from Lemma~\ref{lem:cubeinv}, the following bounds hold pathwise. Since $\Prob(\mathcal{E}^c)\le\delta$ and every cube action has regret at most $2\|\theta\|_1$, the failure event contributes at most $\delta\cdot T\cdot2\|\theta\|_1=2\|\theta\|_1/T$ to the expected regret, absorbed below.

\par\noindent\textbf{Round and confidence bounds.}\quad Each operation costs at most $C(1+\sigma/\tau_k)\log^2(1/\delta_m)$ rounds (Lemma~\ref{lem:cubetest}). Every operation uses at least one round, so $m\le T$; with $\delta=T^{-2}$, $\log(1/\delta_m)=\log(2m^2T^2)\le CL_T$. By Lemma~\ref{lem:cubeinv}(c), phase $k$ executes at most $5s\lceil\log_2(2d)\rceil$ operations, hence at most
\[
N_k\;\le\;C\,s\lambda_d\,(1+2^{k})L_T^2
\]
rounds, using $\sigma/\tau_k=2^k$.

\par\noindent\textbf{Per-query regret.}\quad On $\mathcal{E}$ each probe plays $\hat x\pm v$ with correct certificates. The certified coordinates contribute the same reward to both actions and cancel in the difference. By Lemmas~\ref{lem:cubeprobe} and~\ref{lem:cubeinv}(d), each action has regret at most $2M\le2\|\theta\|_1$ in phase~0 and at most $4s\tau_k$ in phase $k\ge1$. If all coordinates have been certified, playing $\hat x$ for the remaining rounds incurs zero regret.

\par\noindent\textbf{Phase regret.}\quad Phase~0 ($\tau_0=\sigma$, so $1+2^0=2$):
\[
r_0\;\le\;C\,s\lambda_d\,L_T^2\cdot2\|\theta\|_1.
\]
Phase $k\ge1$: since $(1+2^k)\,\tau_k=\tau_k+\sigma\le2\sigma$,
\[
\begin{aligned}
r_k\;&\le\;C\,s\lambda_d\,(1+2^k)L_T^2\cdot4s\tau_k\\ &\le\;8C\,s^2\sigma\lambda_d\,L_T^2.
\end{aligned}
\]

\par\noindent\textbf{Number of started phases.}\quad Each phase $k\ge1$ completed before a later phase starts contains a QME call at accuracy $\tau_k/8$. Under the fixed-budget convention of Appendix~\ref{app:qme-conventions}, this call lasts at least $c_{\rm qme}2^k$ rounds for an absolute $c_{\rm qme}>0$. Thus, if phase $K$ starts, the completed phases $1,\dots,K-1$ alone use at least $c_{\rm qme}\sum_{k=1}^{K-1}2^k$ rounds, and only $O(\log(2+T))$ phases can start. A phase truncated by budget exhaustion has regret at most its full-phase bound, since truncation removes nonnegative terms.

\par\noindent\textbf{Summation.}\quad
\[
\begin{aligned}
Z_T\,\mathbf{1}_{\mathcal{E}} &\le r_0+\!\!\sum_{k\ge1\ \mathrm{started}}\!\! r_k \le2C\,s\|\theta\|_1\lambda_d\,L_T^2\\ &\quad+16C\,s^2\sigma\lambda_d\,L_T^2\log_2(2+T).
\end{aligned}
\]
Taking expectations and adding the failure-event contribution proves Theorem~\ref{thm:cube}.
\end{proof}

\FloatBarrier

\section{Euclidean-Ball Initialization and Local Refinement}\label{app:sphere}
\suppressfloats[t]

This section proves the initialization and local-refinement guarantees used in Section~\ref{sec:polylog}. We use the confidence and budget conventions of Appendix~\ref{app:notation}. Equation numbers without a letter prefix refer to the main paper.

\subsection{Proof of the initialization guarantees}\label{app:initialization}

\begin{lemma}[Initialization guarantee]\label{lem:initialization}
Let $1\le s\le d$, $\sigma>0$, $T\ge1$, and $B=\|\theta\|_2$. Run Algorithm~\ref{alg:initialize} with total confidence $\delta_T$ and the shared operation counter. There is an event $E$ with $\Prob(E)\ge1-\delta_T$ on which every completed statistical operation satisfies its stated guarantee. If initialization completes on $E$ and $B>0$, its output satisfies~\eqref{eq:init-contract-main}. Its expected regret, including any horizon-truncated prefix, is at most the quantity in~\eqref{eq:init-regret-main}.
\end{lemma}

\begin{proof}
The confidence event is obtained by the shared adaptive union bound in Appendix~\ref{app:notation}. The random failure of a scale test to see a signal is handled in expectation below, rather than being included as a statistical failure.

\par\noindent\textbf{Scale descent.}\quad
At scale $\varepsilon_j$, let $Z=\sum_i\zeta_i\theta_i$. An accurate estimate of $\langle\zeta/\sqrt d,\theta\rangle$ differs from $Z/\sqrt d$ by at most $\varepsilon_j/(4\sqrt d)$. A fire therefore implies $|Z|>\varepsilon_j/2$, and hence
\[
\bar\varepsilon\le2\|\theta\|_1\le2\sqrt s B
\]
on $E$. For $B=0$ this excludes every fire. For $B>0$, let $j_\star$ be the first nonnegative integer with $\varepsilon_{j_\star}<B/\sqrt s$. The strict inequality accommodates the strict firing threshold. Lemma~\ref{lem:signanti} and $\max_i|\theta_i|\ge B/\sqrt s$ imply that, at every scale $j\ge j_\star$, a fresh sign draw forces a fire on accurate estimation with probability at least $1/2$. Two draws miss with probability at most $1/4$.

If the descent reaches $j_\star+m$ on $E$, all preceding $m$ eligible scale tests must have missed their independent sign witnesses. Thus
\[
\Prob(E\cap\{\text{reach }j_\star+m\})\le4^{-m}.
\]
This is a bound on a joint event and does not condition the signs on the global accuracy event. It remains valid if fresh latent signs extend the process beyond the actual horizon. If $\bar\varepsilon$ denotes the first fired scale of that extension, geometric summation gives
\begin{equation}\label{eq:init-overshoot}
\E\left[\frac{B}{\bar\varepsilon}\mathbf1_E\right]
\le C\left(\sqrt s+\frac{B}{\varepsilon_0}\right).
\end{equation}
For $j_\star>0$, $\varepsilon_{j_\star}\ge B/(2\sqrt s)$; for $j_\star=0$, the second term retains the possible overshoot already present at the initial scale.

A scale test costs $O(\max\{1,\sigma\sqrt d/\varepsilon_j\}L_T)$ rounds, each with regret at most $2B$. There are $O(L_T)$ scales above $\sigma\sqrt d$, costing $O(BL_T^2)$. Below that scale, inverse precision grows geometrically. Equation~\eqref{eq:init-overshoot}, or the same reach-tail sum applied to the executed prefix, bounds the remaining expected scale-descent regret by
\[
O(\sqrt{sd}\,\sigma L_T)+O(BL_T/(\sqrt d T)).
\]
The second term uses $\varepsilon_0=\sigma dT$ and is absorbed by the norm-dependent term in~\eqref{eq:init-regret-main}.

\par\noindent\textbf{Norm trigger and output accuracy.}\quad
A completed bisection output at resolution $\widetilde\varepsilon_j$ obeys
\[
\|\hat\theta^{(j)}-\theta\|_2\le\sqrt{2s}\,\widetilde\varepsilon_j.
\]
At the first trigger $J$, the reverse triangle inequality gives
\[
B\ge11\sqrt{2s}\,\widetilde\varepsilon_J.
\]
If $J\ge1$, the preceding completed nontriggering stage gives
\[
B\le13\sqrt{2s}\,\widetilde\varepsilon_{J-1}
=26\sqrt{2s}\,\widetilde\varepsilon_J.
\]
If $J=0$, the correct inverse-scale envelope is instead $B/\bar\varepsilon$. Combining these cases with \eqref{eq:init-overshoot} yields
\begin{equation}\label{eq:init-trigger-envelope}
\E\left[\frac{B}{\widetilde\varepsilon_J}\mathbf1_E\right]
\le C\left(\sqrt s+\frac{B}{\varepsilon_0}\right).
\end{equation}
In particular, a two-sided deterministic estimate $\widetilde\varepsilon_J=\Theta(B/\sqrt s)$ is unnecessary and would overlook $J=0$ overshoot.

The two additional stages give
\[
\|\hat\theta_0-\theta\|_2
\le\frac{\sqrt{2s}\,\widetilde\varepsilon_J}{4}
\le B/44.
\]
This also implies $|\hat B-B|\le B/44$ and a nonzero output when $B>0$. Soundness gives $\hat S_0\subseteq S$. Since $B\rho_0/4=B/44$, the initial invariant follows.

\par\noindent\textbf{Bisection cost and truncated stages.}\quad
The arbitrary-scale bound of Appendix~\ref{app:identification} gives, for a full stage at resolution $\varepsilon$,
\[
O\left(\frac{\sqrt{sd}\,\sigma}{\varepsilon}L_T^2
+s\lambda_d L_T^2\right)
\]
rounds. The inverse-resolution costs form a geometric series through the trigger and the two additional stages. Multiplying by $2B$ and applying \eqref{eq:init-trigger-envelope} bounds their expected regret by
\[
O(s\sqrt d\,\sigma L_T^2)
+O\left(\frac{B\sqrt{s/d}}{T}L_T^2\right).
\]
The latter is absorbed by $Cs\lambda_d BL_T^3$.

Because $\bar\varepsilon\le2\sqrt s B$, the norm trigger occurs within $O(\log(2s))$ completed bisection stages on $E$. Their unit-query floors therefore contribute $O(s\lambda_d BL_T^3)$.

The same envelopes cover horizon exhaustion. In the first norm-trigger stage there is no preceding nontrigger; bound its executed prefix using $B/\bar\varepsilon$ and \eqref{eq:init-overshoot}. In each later attempted stage, the preceding completed nontrigger supplies $B\le26\sqrt{2s}\,\widetilde\varepsilon_j$. If the horizon ends after the trigger, either extra stage costs at most its full-stage envelope. A prefix only removes nonnegative regret, so no unfinished estimate is required by the argument. Finally, $\Prob(E^c)\le\delta_T$ and $Z_T\le2BT$ bound the failure contribution by $2BT\delta_T$, which is absorbed by the norm term. Adding the scale-descent and bisection contributions proves the result.
\end{proof}

\subsection{Normalized probes and analytic correction}
For $\nu(z)=z/\|z\|_2$, differentiation at a unit vector gives
\[
D\nu_{\hat x}[u]=(I-\hat x\hat x^\top)u=P_\perp u.
\]
Thus normalization keeps the tangent component to first order. The normalization retraction has this derivative on tangent increments~\citep[Examples~3.6.1 and 4.1.1]{AbsilEtAl2008}; our formulas also retain the radial overlap when $u$ is not tangent. Throughout the probe calculations, write $a=\langle\hat x,\theta\rangle$, $b=\langle u,\theta\rangle$ and $c=\langle\hat x,u\rangle$.
\begin{lemma}\label{lem:subopt}
In the setting of Lemma~\ref{lem:probe}, let $B=\|\theta\|_2$ and suppose that $\Delta(\hat x)=B-a\le\bar\Delta\le B$. For either sign and $0<\gamma\le1/4$,
\[
\Delta(x_{\pm\gamma})\le\bar\Delta+\gamma\sqrt{2B\bar\Delta}+3B\gamma^2.
\]
For $0<\bar\Delta\le B/16$, the choice $\gamma=\sqrt{\bar\Delta/B}$ bounds the regret of each probe by $6\bar\Delta$. If $\bar\Delta=0$, then $\hat x$ is optimal.
\end{lemma}

\begin{algorithm}[ht]
\caption{\textsc{ProbeEstimate}$(\hat x,u,\gamma,\eta,\delta)$} \label{alg:probeest}
\begin{algorithmic}[1]
\State $x_{\pm\gamma}\gets(\hat x\pm\gamma u)/\|\hat x\pm\gamma u\|_2$
\State $\hat\mu_+\gets\mathrm{QME}(x_{+\gamma},\ \gamma\eta,\ \delta/2)$;\quad $\hat\mu_-\gets\mathrm{QME}(x_{-\gamma},\ \gamma\eta,\ \delta/2)$
\State \Return $\widehat D_\gamma(u)\gets(\hat\mu_+-\hat\mu_-)/(2\gamma)$
\end{algorithmic}
\end{algorithm}

\begin{lemma}\label{lem:probeest}
\textsc{ProbeEstimate}$(\hat x,u,\gamma,\eta,\delta)$ (Algorithm~\ref{alg:probeest}) returns an estimate that, with probability at least $1-\delta$, satisfies $|\widehat D_\gamma(u)-D_\gamma|\le\eta$, where $D_\gamma$ is the differenced functional of Lemma~\ref{lem:probe}. Its exact fixed-budget cost is
\[
2\left\lceil
\Cq\max\left\{1,\frac{\sigma}{\gamma\eta}\right\}
\log\frac{2}{\delta}
\right\rceil
\]
rounds, and both actions are the local perturbations $x_{\pm\gamma}$ of Lemma~\ref{lem:subopt}.
\end{lemma}

\begin{proof}
Each QME call errs by at most $\gamma\eta$ with probability at least $1-\delta/2$; dividing the difference by $2\gamma$ gives $|\widehat D-D|\le(\gamma\eta+\gamma\eta)/(2\gamma)=\eta$. The cost is two QME calls at accuracy $\gamma\eta$.
\end{proof}

For the derivations of~\eqref{eq:corrected-main} and~\eqref{eq:probecorrbound}, fix $c$ and abbreviate $\beta_n(c)$, $P_\ell(c,z)$ and $Q_\ell(c,z)$ as $\beta_n$, $P_\ell(z)$ and $Q_\ell(z)$, respectively.

Detection probes satisfy $\supp(u)\cap\supp(\hat x)=\emptyset$, so $c=0$ and~\eqref{eq:corrected-main} reduces to $\widehat D_\gamma(u)/Q_\ell(\gamma^2)$.

\subsubsection{Raw probe bias}\label{app:sphere-probes}
Write $q(t)=1+2ct+t^2$, $g(t)=q(t)^{-1/2}$, and $F(s)=(a+sb)\,g(s)$, so that $\langle x_{\pm\gamma},\theta\rangle=F(\pm\gamma)$ and $D_\gamma$ is the central (symmetric) difference quotient of $F$ at $0$:
\[
\begin{aligned}
D_\gamma\;&=\;\frac{F(\gamma)-F(-\gamma)}{2\gamma}\\ &=\;a\cdot\frac{g(\gamma)-g(-\gamma)}{2\gamma}\;+\;b\cdot\frac{g(\gamma)+g(-\gamma)}{2}.
\end{aligned}
\]
By Cauchy--Schwarz $|c|\le1$, so $g$ is the Legendre generating function $g(t)=\sum_{n\ge0}\beta_n t^n$ with $\beta_n=P_n(-c)$ and $|\beta_n|\le1$~\cite{AAR1999,DLMF}, the series converging absolutely for $|t|<1$. The central difference keeps the odd part of the series and the symmetric average keeps the even part:
\[
\begin{gathered}
\frac{g(\gamma)-g(-\gamma)}{2\gamma}=\sum_{j\ge0}\beta_{2j+1}\gamma^{2j},\\ \frac{g(\gamma)+g(-\gamma)}{2}=\sum_{j\ge0}\beta_{2j}\gamma^{2j}.
\end{gathered}
\]
The $j=0$ terms are $\beta_1=-c$ and $\beta_0=1$; bounding the remaining geometric tails by $|\beta_n|\le1$,
\[
\begin{gathered}
\Bigl|\frac{g(\gamma)-g(-\gamma)}{2\gamma}-(-c)\Bigr|\;\le\;\sum_{j\ge1}\gamma^{2j} =\frac{\gamma^2}{1-\gamma^2},\\ \Bigl|\frac{g(\gamma)+g(-\gamma)}{2}-1\Bigr|\;\le\;\frac{\gamma^2}{1-\gamma^2}.
\end{gathered}
\]
Since $D_\gamma=a\,\bigl(\tfrac{g(\gamma)-g(-\gamma)}{2\gamma}\bigr) +b\,\bigl(\tfrac{g(\gamma)+g(-\gamma)}{2}\bigr)$ and $b-ac=a\beta_1+b\beta_0$, the two displays give, with $|a|,|b|\le\|\theta\|_2$,
\[
\begin{aligned}
\bigl|D_\gamma-(b-ac)\bigr| &\le\bigl(|a|+|b|\bigr)\frac{\gamma^2}{1-\gamma^2} \le\frac{2\|\theta\|_2\,\gamma^2}{1-\gamma^2}\\ &\le3\,\|\theta\|_2\,\gamma^2\qquad(\gamma\le\tfrac14),
\end{aligned}
\]
using $1/(1-\gamma^2)\le16/15$. Finally $b-ac=\langle u,\theta\rangle-\langle\hat x,\theta\rangle\langle\hat x,u\rangle =\langle u,P_\perp\theta\rangle$.

\subsubsection{Local probe regret}
Since $g(t)=\sum_{n\ge0}\beta_n t^n$ with $\beta_0=1$, $\beta_1=-c$ and $|\beta_n|\le1$~\cite{AAR1999,DLMF}, we have $g(\pm\gamma)=1\mp c\gamma+r_\pm$ with $r_\pm=\sum_{n\ge2}\beta_n(\pm\gamma)^n$, so $|r_\pm|\le\sum_{n\ge2}\gamma^n=\gamma^2/(1-\gamma)\le\tfrac43\gamma^2$ for $\gamma\le\tfrac14$. Expanding,
\[
\begin{gathered}
\langle x_{\pm\gamma},\theta\rangle=(a\pm\gamma b)\,g(\pm\gamma) =a\pm\gamma(b-ac)-bc\gamma^2+\rho,\\ |\rho|=|(a\pm\gamma b)\,r_\pm|\le(|a|+\gamma|b|)\tfrac43\gamma^2\le\tfrac53\|\theta\|_2\gamma^2 .
\end{gathered}
\]
Hence, with $B=\|\theta\|_2$ and $|bc|\le B$,
\[
\Delta(x_{\pm\gamma})\le\Delta(\hat x)+\gamma\,|\langle u,P_\perp\theta\rangle|+\tfrac83 B\gamma^2.
\]
Since $\Delta(\hat x)=B-a\le\bar\Delta$, we have $|\langle u,P_\perp\theta\rangle|\le\|P_\perp\theta\|_2=\sqrt{(B-a)(B+a)}\le\sqrt{2B\bar\Delta}$. Substituting this estimate and using $\tfrac83\le3$ proves the first bound in Lemma~\ref{lem:subopt}. For $0<\bar\Delta\le B/16$, we may take $\gamma=\sqrt{\bar\Delta/B}\le1/4$. The bound then gives $\Delta(x_{\pm\gamma})\le(4+\sqrt2)\bar\Delta\le6\bar\Delta$.

\subsubsection{Corrected probe bias}
\paragraph{Coefficient bounds.} The roots are $t=-c\pm i\sqrt{1-c^2}$, of modulus $1$, so $q(t)=1+2ct+t^2$ is nonvanishing on the simply connected disk $|t|<1$ with $q(0)=1$; hence $q^{-1/2}$ has an analytic branch there \citep[Ch.~4, Sec.~4.4, Cor.~2]{Ahlfors1979}. Writing $q(t)=1-2(-c)t+t^2$, the classical Legendre generating function \citep[Sec.~6.4] {AAR1999} and \citep[Eq.~18.12.11]{DLMF},
\[
\frac{1}{\sqrt{1-2xt+t^2}}\;=\;\sum_{n\ge0}P_n(x)\,t^n\qquad(|t|<1,\ |x|\le1),
\]
identifies $\beta_n=P_n(-c)$; since $|c|\le1$ and $|P_n(x)|\le1$ on $[-1,1]$ \citep[Sec.~18.14(i), Eq.~18.14.1]{DLMF}, we obtain $|\beta_n|\le1$. \paragraph{Difference expansion.} $\langle x_t,\theta\rangle=(a+tb)\,g(t)$, whose coefficient of $t^{2j+1}$ is $a\beta_{2j+1}+b\beta_{2j}$; the symmetric difference $D_\gamma$ retains exactly these, the series converging absolutely for $|\gamma|<1$. The leading identity is $\beta_1+c\beta_0=0$. \paragraph{Stable correction.} First take $\widehat D_\gamma=D_\gamma$ to bound the analytic correction. Write $P,Q$ for $P_\infty(\gamma^2),Q_\infty(\gamma^2)$ and $P_\ell,Q_\ell$ for the truncations at the same argument. Substituting the difference expansion,
\[
\begin{aligned}
\widehat O^{(\ell)}_\gamma-(b-ac) \;&=\;(a-\hat a)\,\frac{P_\ell+c\,Q_\ell}{Q_\ell}\\ &\quad+\frac{a\,(P-P_\ell)+b\,(Q-Q_\ell)}{Q_\ell}.
\end{aligned}
\]
Use the Legendre bound $|\beta_n|\le1$ above. For $0<\gamma\le1/8$ the tails satisfy
\[
|P-P_\ell|+|Q-Q_\ell|\;\le\;2\sum_{j>\ell}\gamma^{2j}=\frac{2\gamma^{2\ell+2}}{1-\gamma^2};
\]
the cancellation $\beta_1+c\beta_0=0$ removes the $j=0$ term, leaving
\[
\begin{gathered}
|P_\ell+cQ_\ell|\;\le\;\sum_{j\ge1}\bigl(|\beta_{2j+1}|+|c|\,|\beta_{2j}|\bigr)\gamma^{2j} \;\le\;\frac{2\gamma^2}{1-\gamma^2},\\ |Q_\ell-1|\;\le\;\sum_{j\ge1}\gamma^{2j}=\frac{\gamma^2}{1-\gamma^2},
\end{gathered}
\]
so $Q_\ell\ge1-\gamma^2/(1-\gamma^2)\ge62/63$ and $1/Q_\ell\le63/62$. Combining with $|a|,|b|\le\|\theta\|_2$ and $1/(1-\gamma^2)\le64/63$,
\[
\begin{aligned}
\bigl|\widehat O^{(\ell)}_\gamma-(b-ac)\bigr| &\le\frac{63}{62}\Bigl(\frac{2\gamma^2}{1-\gamma^2}\,|a-\hat a| +\frac{2\gamma^{2\ell+2}}{1-\gamma^2}\,\|\theta\|_2\Bigr)\\ &\le3\,|a-\hat a|\gamma^2+3\,\|\theta\|_2\gamma^{2\ell+2}.
\end{aligned}
\]
Finally $b-ac=\langle u,\theta\rangle-\langle u,\hat x\rangle\langle\hat x,\theta\rangle =\langle u,P_\perp\theta\rangle$, and for $c=0$ the polynomial $q$ is even, hence so is $g$, and all odd $\beta_n$ vanish. If $|\widehat D_\gamma-D_\gamma|\le\eta$, the additional error is at most $\eta/Q_\ell\le5\eta/4$, giving the full statement of Lemma~\ref{lem:probecorr}.

\subsection{Detection and invariant restoration}
At phase $k$, the pool test below uses the parameters of Algorithm~\ref{alg:pdr}.

\begin{algorithm}[ht]
\caption{\textsc{ProbePoolTest}$(P,\tau,\delta')$} \label{alg:pooltest}
\begin{algorithmic}[1]
\State $r\gets|P|$;\quad $R\gets\lceil\log_2(2/\delta')\rceil$
\For{$j=1,\dots,R$}
  \State draw $\zeta^{(j)}\sim\mathrm{Unif}\{\pm1\}^{P}$;\quad $u_j\gets\zeta^{(j)}\odot\mathbf{1}_P/\sqrt r$
  \State $\widehat O_j\gets\widehat O^{(\ell)}_{\gamma_k}(u_j)$ via
  \Statex \hspace{\algorithmicindent}\textsc{ProbeEstimate}$(\hat x_k,u_j,\gamma_k,\tau/(10\sqrt r),\delta'/(2R))$
\EndFor
\State \Return \textsc{NonEmpty} if $\max_j|\widehat O_j|>\tau/(2\sqrt r)$, else \textsc{Empty}
\end{algorithmic}
\end{algorithm}

\begin{lemma}\label{lem:pooltest}
Fix a phase-$k$ execution of Algorithm~\ref{alg:pdr} with $\gamma_k=\rho_k/8$ and $\ell=\lceil\log_2(sd)\rceil+4$. Suppose that $\Delta(\hat x_k)\le\|\theta\|_2\rho_k^2/8$ and $3\|\theta\|_2\gamma_k^{2\ell+2}\le\tau_k/(8\sqrt d)$. The first bound follows from the phase invariant, and the second is verified in the proof of Lemma~\ref{lem:ballphase}. Set $\tau=\tau_k$, take $0<\delta'<1$ and let $P\subseteq U_k=[d]\setminus\hat S_k$ have size $r=|P|>1$. With probability at least $1-\delta'$, the following guarantees hold.
\begin{enumerate}[label=(\roman*),itemsep=1pt]
\item if \textsc{ProbePoolTest} returns \textsc{NonEmpty}, then $P\cap\supp(\theta)\neq\emptyset$, a new support component, since $P\cap\hat S_k=\emptyset$;
\item if it returns \textsc{Empty}, then $\max_{i\in P}|\theta_i|<\tau$.
\end{enumerate}
Its exact fixed-budget cost is
\[
2R\left\lceil
\Cq\max\left\{1,\frac{10\sigma\sqrt r}{\gamma_k\tau}\right\}
\log\frac{4R}{\delta'}
\right\rceil
\]
rounds. By Lemma~\ref{lem:subopt}, each query at $x_{\pm\gamma_k}$ incurs regret at most $\|\theta\|_2\rho_k^2/2$.
\end{lemma}

\begin{proof}
Since $\supp(u_j)\subseteq P\subseteq U_k$ and $\supp(\hat x_k)\subseteq\hat S_k$, we have $c=0$ and $\langle u_j,P_\perp\theta\rangle=\langle u_j,\theta\rangle=Z_j/\sqrt r$ with $Z_j=\sum_{i\in P}\zeta^{(j)}_i\theta_i$. On the event that all probe estimates meet their guarantee (failure $\le R\cdot\delta'/(2R)=\delta'/2$), each satisfies, by \eqref{eq:probecorrbound} with $\eta=\tau/(10\sqrt r)$ and the analytic-tail bound,
\[
\bigl|\widehat O_j-Z_j/\sqrt r\bigr|\;\le\;\frac{\tau}{8\sqrt r}+\frac{\tau}{8\sqrt d}\;\le\;\frac{\tau}{4\sqrt r}.
\]
(i) \textsc{NonEmpty} forces some $|\widehat O_j|>\tau/(2\sqrt r)$, hence $|Z_j|>\bigl(\tau/(2\sqrt r)-\tau/(4\sqrt r)\bigr)\sqrt r=\tau/4>0$, which requires $P\cap\supp(\theta)\neq\emptyset$. (ii) If $\max_{i\in P}|\theta_i|\ge\tau$, then by Lemma~\ref{lem:signanti} each repetition independently has $|Z_j|\ge\tau$ with probability at least $1/2$, whence $|\widehat O_j|\ge\tau/\sqrt r-\tau/(4\sqrt r)=3\tau/(4\sqrt r)>\tau/(2\sqrt r)$ and the test fires; all $R$ repetitions miss with probability at most $2^{-R}\le\delta'/2$. A union bound gives the claim. The cost is $R$ repetitions of two QME calls at accuracy $\gamma_k\cdot\tau/(10\sqrt r)$, and the regret bound on the actions is Lemma~\ref{lem:subopt} under the invariant $\mathcal{I}_k$.
\end{proof}

The recursion and singleton rule are specified in Algorithm~\ref{alg:pdr}. Lemma~\ref{lem:ballphase} proves their accuracy jointly with the subsequent coordinate reconstruction.

For the phase analysis, let $\mathcal I_k$ denote~\eqref{eq:ball-invariant-main} together with the support and normalized-direction relations $\supp(\hat\theta_k)\subseteq\hat S_k\subseteq S$ and $\hat x_k=\hat\theta_k/\|\hat\theta_k\|_2$. The phase parameters and updates are those of Algorithm~\ref{alg:pdr}, and the initialization's norm estimate satisfies Lemma~\ref{lem:initialization}. For coordinate reconstruction, write $a_k=\langle\hat x_k,\theta\rangle$ and $c_i=\langle\hat x_k,e_i\rangle$. By Lemma~\ref{lem:smooth}, $\mathcal I_k$ gives $\Delta(\hat x_k)\le B\rho_k^2/8$.

\begin{lemma}[One-phase guarantee]\label{lem:ballphase}
Suppose initialization has succeeded and the phase-$k$ invariant $\mathcal I_k$ holds. On the joint event of the phase's statistical guarantees, detection adds only elements of $S$ and, upon completion, finds every unresolved $i$ with $|\theta_i|\ge\tau_k$. Completing the reconstruction restores $\mathcal I_{k+1}$. Every query of the phase has regret at most $B\rho_k^2/2$, and its total regret is at most
\[
Cs\sqrt d\,\sigma L_T^2
+Cs\lambda_d B\rho_k^2 L_T^2.
\]
The same envelope bounds an executed prefix of the phase.
\end{lemma}
\begin{proof}
\par\noindent\textbf{Accuracy budget.}\quad
Since $\hat B\ge(43/44)B$, $\rho_k\le1/11$ and $\ell=\lceil\log_2(sd)\rceil+4$, direct substitution gives
\[
3B(\rho_k/8)^{2\ell+2}
\le\frac{\hat B\rho_k}{128\sqrt{2sd}}
=\frac{\tau_k}{8\sqrt d}.
\]
Detection probes have $c=0$, so no incumbent-mean error enters their correction. Lemma~\ref{lem:pooltest} therefore applies. At a singleton, use $\eta=\tau_k/5$ and the sharper bound $Q_\ell^{-1}\le63/62$ established above. To bound the analytic tail, write $n=\lceil\log_2(sd)\rceil$, so $\ell=n+4$ and $\sqrt s\le2^{n/2}$. Then
\[
\begin{aligned}
\frac{3B\gamma_k^{2\ell+2}}{\tau_k}
&=6\sqrt{2s}\frac{B}{\hat B}\gamma_k^{2n+9}\\
&\le\frac{264\sqrt2}{43\cdot88^9}
\left(\frac{\sqrt2}{88^2}\right)^n
<\frac1{128}.
\end{aligned}
\]
Thus the corrected singleton estimate has error at most
\[
\left(\frac{63}{310}+\frac1{128}\right)\tau_k
<\frac{\tau_k}{4}.
\]
The certification condition $|\widehat O|\ge3\tau_k/4$ therefore gives soundness and includes every $|\theta_i|\ge\tau_k$.

For refinement use \textsc{ProbeEstimate} with $\eta=\tau_k/5$ and a shared estimate satisfying $|\hat a_k-a_k|\le\tau_k/2$. Reconstruct each coordinate by adding $c_i\hat a_k$. Equation~\eqref{eq:probecorrbound} gives
\[
\begin{aligned}
|\hat\theta_{k+1,i}-\theta_i|
&\le\frac{\tau_k}{4}
+3\frac{\tau_k}{2}\gamma_k^2
+\frac{\tau_k}{8\sqrt d}
+\frac{\tau_k}{2}\\
&\le\tau_k,
\end{aligned}
\]
where $\gamma_k\le1/88$. This display retains the analytic-tail term explicitly.

Every omitted support coordinate has magnitude below $\tau_k$, and $\hat S_{k+1}\subseteq S$. The two error sets partition $S$, so
\[
\|\hat\theta_{k+1}-\theta\|_2^2
\le s\tau_k^2
\le\frac{(45/44)^2 B^2\rho_k^2}{512}
\le\left(\frac{B\rho_{k+1}}4\right)^2.
\]
The estimate is nonzero, completing the invariant induction.

\par\noindent\textbf{Queries and regret.}\quad
Lemma~\ref{lem:smooth} and $\mathcal I_k$ give incumbent regret at most $B\rho_k^2/16$, and hence also the looser $B\rho_k^2/8$. Lemma~\ref{lem:subopt} with $\gamma_k=\rho_k/8$ bounds the local probe regret by $B\rho_k^2/2$.

At depth $j$ there are at most $\min(2^j,2s)$ tested pools. The pool cost in Lemma~\ref{lem:pooltest}, together with the level sum in Appendix~\ref{app:identification}, gives
\[
N_{k,\rm detect}
\le C\frac{s\sqrt d\,\sigma}{B\rho_k^2}L_T^2
+Cs\lambda_d L_T^2.
\]
Refining at most $s$ coordinates costs
\[
N_{k,\rm refine}
\le C\frac{s^{3/2}\sigma}{B\rho_k^2}L_T+CsL_T.
\]
The shared incumbent estimate costs
\[
N_{k,\rm incumbent}
\le C\frac{\sigma\sqrt s}{B\rho_k}L_T+CL_T.
\]
Multiply by the corresponding per-query regret. Since $s\le d$ and $\rho_k\le1$, all precision-dependent contributions are bounded by $Cs\sqrt d\,\sigma L_T^2$, and the query floors by $Cs\lambda_d B\rho_k^2L_T^2$. Truncation removes nonnegative regret terms and returns no unfinished estimate, so the same envelope covers the last prefix.
\end{proof}

\subsection{Proof of Theorem~\ref{prop:horizonfree}}\label{app:proof-sphere}
For $T=1$, $Z_1\le2B$ is absorbed by the stated norm term with positive logarithms. For $T\ge2$, take $\delta=\delta_T=T^{-2}$. If $B=0$, regret is identically zero. For $B>0$, Lemma~\ref{lem:initialization} covers every initialization outcome, including budget exhaustion. If initialization finishes on the good event, it establishes $\mathcal I_0$ and a nonempty support, and Lemma~\ref{lem:ballphase} applies inductively thereafter.

Every completed phase contains a coordinate-refinement request because the detected sets only grow. Its deterministic budget is at least a constant multiple of $\sigma/(\gamma_k\tau_k)$, and hence of $\sigma4^k/B$. If phase $K$ starts, the preceding completed requests therefore require a geometric sum of these budgets. It follows that the number of started phases is
\[
O\left(\log\left(2+\frac{TB}{\sigma}\right)\right).
\]
The bound includes phases for which the unit-query floor dominates; when $B/\sigma$ is large, this logarithm also bounds their number.

Summing Lemma~\ref{lem:ballphase} over started phases gives
\[
Cs\sqrt d\,\sigma L_T^2\log\left(2+\frac{TB}{\sigma}\right)
+Cs\lambda_d BL_T^2\sum_{k\ge0}\rho_k^2.
\]
The squared angular scales sum geometrically. Adding the initialization bound and the failure contribution $2BT\delta_T$ proves
\[
\Reg(T)\le Cs\sqrt d\,\sigma L_T^2\log\left(2+\frac{TB}{\sigma}\right)
+Cs\lambda_d BL_T^3.
\]
For nonzero $\theta$, the ball optimum is attained on the sphere and every algorithmic action is a sphere action, so the upper guarantee transfers to $B_2^d$.

\section{Lower Bounds in the Canonical Staged Model}\label{app:lower}

The lower bounds concern a specified reward synthesizer and a measurement-separated learner. They separately constrain support identification and cumulative regret. The cube hard family hides independent coordinate signs; the ball hard family hides a small orthogonal direction among $d-1$ possible coordinates. Both arguments compare transcript distributions through a full-unitary hybrid bound.

For comparison, \citet{Hu2026Regret} study learners that query one classically chosen arm at a time and may retain quantum memory between queries. For the action set $\{e_1,\ldots,e_d\}$, they prove a minimax regret lower bound of $\Omega(\sigma d\log T)$ for rewards with means in $[0,1]$ and standard deviations at most $\sigma$. The bound assumes $d\ge 2$ and $d\max\{1,\sigma\}\le T^{1-\alpha}$ for fixed $\alpha\in(0,1)$. On the cube and the ball, a single query can probe several coordinates, so this lower bound does not transfer directly.

For classical distributions use $\mathrm{TV}(P,Q)=\tfrac12\|P-Q\|_1$; for quantum states use $D(\rho,\rho')=\tfrac12\|\rho-\rho'\|_{\rm tr}$. A measurement cannot increase trace distance, and any bounded statistic satisfies $|\E_P f-\E_Q f|\le2\|f\|_\infty\mathrm{TV}(P,Q)$~\citep[Theorem~3.4 and Corollary~3.40]{Watrous2018}.

\subsection{Oracle completion and staged hybrid}
\begin{assumption}\label{ass:canonical}
Fix $\sigma>0$ and a normalized reference vector $\varphi_0\in L^2(\R)$ independent of the parameter. In $\mathbb C^2\otimes L^2(\R)$ set $|0\rangle=|0\rangle_{\rm flag}\otimes|\varphi_0\rangle$. For each $(x,\theta)$ define
\[
|\psi_{x,\theta}\rangle:=|1\rangle\otimes\!\int\!\sqrt{\mathcal{N}\bigl(y;\langle x,\theta\rangle,\sigma^2\bigr)}\,|y\rangle\,dy
\]
so that $\langle0|\psi_{x,\theta}\rangle=0$. The integral denotes the normalized Gaussian wavefunction in the generalized outcome basis. This is an exact continuous-variable oracle; no finite-register discretization is implicit in the definition. The canonical Gaussian synthesizer is the Givens rotation carrying $|0\rangle$ to $|\psi_{x,\theta}\rangle$,
\[
\begin{aligned}
U_{x,\theta}:={}&I-|0\rangle\langle0|-|\psi_{x,\theta}\rangle\langle\psi_{x,\theta}|\\
&+|\psi_{x,\theta}\rangle\langle0|-|0\rangle\langle\psi_{x,\theta}|,
\end{aligned}
\]
the identity on the orthocomplement of $\mathrm{span}\{|0\rangle,|\psi_{x,\theta}\rangle\}$. On that two-dimensional span,
$U_{x,\theta}|0\rangle=|\psi_{x,\theta}\rangle$ and
$U_{x,\theta}|\psi_{x,\theta}\rangle=-|0\rangle$, so the displayed operator is unitary. The algorithm is granted $U_{x,\theta}$, its inverse, and controlled versions, one access per round as in Assumption~\ref{ass:oracle}. Measuring the data register of $U_{x,\theta}|0\rangle$ produces a sample from $\mathcal N(\langle x,\theta\rangle,\sigma^2)$. The full unitary completion is fixed because the hybrid argument must control its action on arbitrary input states, not only on $|0\rangle$.
\end{assumption}

\begin{lemma}\label{lem:opdist}
For the canonical synthesizer, the output states have overlap equal to the Bhattacharyya coefficient of the two reward Gaussians, $\langle\psi_{x,\theta}|\psi_{x,\theta'}\rangle=\exp\bigl(-\langle x,\theta-\theta'\rangle^2/(8\sigma^2)\bigr)=:F$. Consequently, with the absolute constant $c_0=\tfrac12$ and writing $|\psi\rangle=|\psi_{x,\theta}\rangle$, $|\psi'\rangle=|\psi_{x,\theta'}\rangle$,
\[
\tfrac12\bigl\||\psi\rangle\!\langle\psi|-|\psi'\rangle\!\langle\psi'|\bigr\|_{\mathrm{tr}}
=\sqrt{1-F^2}\le\frac{c_0\,|\langle x,\theta-\theta'\rangle|}{\sigma},
\]
and, for the Givens completion, the same gap controls the full operator distance,
\[
\bigl\|U_{x,\theta}-U_{x,\theta'}\bigr\|_{\mathrm{op}}\le\frac{3\,c_0\,|\langle x,\theta-\theta'\rangle|}{\sigma},
\]
a bound inherited verbatim by inverses and controlled versions.
\end{lemma}

\begin{lemma}\label{lem:hybrid}
Let $\mathsf{A}$ be any staged algorithm. In stage $k$ it selects an action $x_k$ and a query count $N_k$ as a classical, possibly randomized function of the classical transcript $H_{k-1}$, initializes a fresh quantum workspace, applies $N_k$ calls to $U_{x_k,\cdot}$, its inverse, or a controlled version (with arbitrary $\theta$-independent gates interleaved), then measures and discards the workspace, appending only the classical outcome to form $H_k$; no quantum state is retained between stages. On the expanded timeline, with $x_t=x_k$ for each of the $N_k$ query rounds of stage $k$ and $T=\sum_k N_k$, let $p,p'$ be the output distributions under $\theta,\theta'$. Then
\[
\mathrm{TV}(p,p')\;\le\;\frac{6c_0}{\sigma} \sum_{t=1}^{T}\E_{\theta}\bigl[\,|\langle x_t,\theta-\theta'\rangle|\,\bigr],
\]
where $\E_\theta$ is taken under the run with oracle parameter $\theta$ throughout.
\end{lemma}

As in the staged reward access of \citet{WanEtAl2022}, each action is chosen classically. The stage structure permits coherence within each QME batch and carries only classical information between batches.

\subsection{Support-identification cost}
\begin{theorem}\label{thm:lbball}
Let $\mathsf{A}$ be any staged algorithm with access to the canonical oracle of Assumption~\ref{ass:canonical} that plays actions $x_t\in B_2^d$ and, for every $s$-sparse $\theta$ ($s\ge1$), outputs support information satisfying Theorem~\ref{thm:bisect}(a)--(b) at resolution $\varepsilon$ with probability at least $2/3$. Then its round count satisfies
\[
T\;\ge\;\frac{\sigma\sqrt{d}}{36\,c_0\,\varepsilon}.
\]
\end{theorem}

The proof extends from the ball to an action set with bounded total coordinate weight.

\begin{corollary}\label{cor:lbgeneral}
Let $\cA\subseteq\R^d$ have finite, nonzero pooling capacity $L_{\cA}:=\sup_{x\in\cA}\|x\|_1$. Under the support-identification hypotheses of Theorem~\ref{thm:lbball}, with actions restricted to $\cA$, its proof uses $\sum_t\E_0\|x_t\|_1\le TL_{\cA}$ in place of $T\sqrt d$ and yields
\[
T\;\ge\;\frac{1}{36\,c_0}\cdot\frac{d}{L_{\cA}}\cdot \frac{\sigma}{\varepsilon}.
\]
Theorem~\ref{thm:lbball} is the case $\cA=B_2^d$, for which $\sup_{x\in B_2^d}\|x\|_1=\sqrt d$.
\end{corollary}

\begin{remark}\label{rem:dichotomy}
The reciprocal pooling capacity $d/L_{\cA}$ is $\sqrt d$ on the ball and $1$ on the cube. Thus Theorem~\ref{thm:lbball} identifies the ball's search factor for fixed sparsity, up to logarithms, whereas the cube bound constrains the precision cost but leaves its sparsity and logarithmic dimension factors unresolved. These are statements about support-identification queries, not cumulative regret.
\end{remark}

\begin{openproblem}\label{op:directsum}
Determine the optimal sparsity dependence of identification in this staged model. For $0<\varepsilon\le\sigma$, the ball upper bound is $\widetilde O(\sqrt{sd}\,\sigma/\varepsilon)$, while the single-spike argument gives $\Omega(\sqrt d\,\sigma/\varepsilon)$. A blockwise direct-sum or direct-product argument must account for the information acquired across several hidden coordinates; a single-pair hybrid does not establish such a bound. Strong direct-product techniques such as those of \citet{KSW2007} suggest one possible direction.
\end{openproblem}

\subsection{Finite-horizon regret bounds}
The next results quantify cumulative regret directly, with finite-horizon minima that make the instance scale explicit.

\begin{theorem}\label{thm:cubereglb}
Let $\{-1,0,1\}^d\subseteq\cA\subseteq[-1,1]^d$, and let $\mathsf{B}$ be any staged algorithm with access to the canonical oracle of Assumption~\ref{ass:canonical} whose expected regret is at most $R$ on every $s$-sparse instance $\theta$ with $\|\theta\|_\infty=\mu$. Then, for every $1\le s\le d$, every $\mu>0$, and every $T\ge1$,
\[
R\;\ge\;\frac{s}{2}\,\min\Bigl\{\mu T,\ \frac{\sigma}{12c_0}\Bigr\}.
\]
In particular, taking $\mu=\sigma/(12c_0T)$ and $c_0=\tfrac12$: for every algorithm and every horizon there is an $s$-sparse $\theta$ with $\|\theta\|_\infty=\sigma/(6T)$ on which $\Reg(T)\ge s\sigma/12$.
\end{theorem}

For the cube hard family, regret is a sum of nonnegative coordinate losses. Pairing each sign vector with a one-coordinate sign flip therefore yields a direct sum over $s$ coordinates, even though the analogous identification direct sum remains open.

\begin{theorem}\label{thm:reglb}
There is an absolute constant $d_0$ ($d_0=3200$ suffices) such that the following holds for all $d\ge d_0$, $s\ge2$, $\mu>0$, $T\ge1$. Let $\mathsf{B}$ be any staged algorithm with access to the canonical oracle of Assumption~\ref{ass:canonical} that plays actions $x_t\in\cA=B_2^d$ and whose expected regret is at most $R$ on every $s$-sparse instance $\theta$ with $\mu\le\|\theta\|_2\le2\mu$. Then
\[
R\;\ge\;\min\Bigl\{\frac{\sqrt{d}\,\sigma}{1536\,c_0},\ \frac{T\mu}{1024}\Bigr\}.
\]
\end{theorem}

\begin{remark}\label{rem:oracleclass}
The upper algorithms use the reward-access interface of Assumption~\ref{ass:oracle}. The lower bounds in this section fix the canonical Gaussian completion and the measurement-separated class of Lemma~\ref{lem:hybrid}. They constrain the displayed $d$ and $\sigma$ dependencies in their stated instance and horizon regimes. The Gaussian construction is continuous variable, whereas the source-code primitive in Theorem~\ref{thm:qmc} is stated for its source representation. A finite-register comparison requires a separate discretization and implementation argument.
\end{remark}

\begin{openproblem}\label{op:gapfreelb}
Close the remaining sparsity and horizon gaps. In the large-horizon regime, the cube bounds leave a factor $s$ between their leading sparsity terms, and the ball bounds compare $\Omega(\sqrt d\,\sigma)$ with $\widetilde O(s\sqrt d\,\sigma)$. Establishing a growing horizon lower bound for these continuous action sets requires an additional argument beyond the finite-scale hard families used here.
\end{openproblem}

\subsection{Proof of Lemma~\ref{lem:opdist}}
Write $\mu=\langle x,\theta\rangle$, $\mu'=\langle x,\theta'\rangle$, $\delta=\mu-\mu'$, and $\phi_m(y)=\mathcal N(y;m,\sigma^2)$. The synthesizer prepares $|\psi_{x,\theta}\rangle=|1\rangle_{\mathrm{flag}}\otimes\int\sqrt{\phi_\mu(y)}\,|y\rangle\,dy$; the flag, and any purifying register depending only on the outcome $y$, is identical for $\theta$ and $\theta'$ and cancels in the overlap, so
\[
\begin{aligned}
&\langle\psi_{x,\theta}|\psi_{x,\theta'}\rangle =\int\sqrt{\phi_\mu(y)\,\phi_{\mu'}(y)}\,dy\\ &\quad=(2\pi\sigma^2)^{-1/2}\!\int\exp\!\Bigl(-\frac{(y-\mu)^2+(y-\mu')^2}{4\sigma^2}\Bigr)dy .
\end{aligned}
\]
Completing the square with $(y-\mu)^2+(y-\mu')^2=2\bigl(y-\tfrac{\mu+\mu'}{2}\bigr)^2 +\tfrac{\delta^2}{2}$ and $\int(2\pi\sigma^2)^{-1/2}e^{-(y-m)^2/2\sigma^2}\,dy=1$ leaves $F=\langle\psi_{x,\theta}|\psi_{x,\theta'}\rangle=e^{-\delta^2/8\sigma^2}$, the Bhattacharyya coefficient. For pure states $\tfrac12\bigl\||\psi\rangle\!\langle\psi|-|\psi'\rangle\! \langle\psi'|\bigr\|_{\mathrm{tr}}=\sqrt{1-F^2}$ \citep[Eq.~(1.184)]{Watrous2018} and $\|\,|\psi\rangle-|\psi'\rangle\|_2 =\sqrt{2-2F}$. Since $F\in(0,1]$, the elementary inequality $1-e^{-t}\le t$ gives
\[
\begin{gathered}
1-F^2=1-e^{-\delta^2/4\sigma^2}\le\frac{\delta^2}{4\sigma^2},\\ 2-2F=2\bigl(1-e^{-\delta^2/8\sigma^2}\bigr)\le\frac{\delta^2}{4\sigma^2},
\end{gathered}
\]
and taking square roots yields both bounds with the absolute constant $c_0=\tfrac12$; the identities are exact in the continuous-variable model of Assumption~\ref{ass:canonical}.

For the operator-norm clause, write $|\psi\rangle=|\psi_{x,\theta}\rangle$, $|\psi'\rangle=|\psi_{x,\theta'}\rangle$, both orthogonal to $|0\rangle$ by the flag, and $\eta:=\bigl\||\psi\rangle-|\psi'\rangle\bigr\|_2=\sqrt{2-2F}$. Subtracting the two Givens rotations of Assumption~\ref{ass:canonical}, the terms in $I$ and $|0\rangle\langle0|$ cancel:
\[
\begin{aligned}
U_{x,\theta}-U_{x,\theta'} \;=\;&-\bigl(|\psi\rangle\langle\psi|-|\psi'\rangle\langle\psi'|\bigr)\\ &+\bigl(|\psi\rangle-|\psi'\rangle\bigr)\langle0| -|0\rangle\bigl(\langle\psi|-\langle\psi'|\bigr).
\end{aligned}
\]
The last two terms are rank one with operator norm $\eta$ each; for the first, $\bigl\||\psi\rangle\langle\psi|-|\psi'\rangle\langle\psi'|\bigr\|_{\mathrm{op}}=\sqrt{1-F^2}\le\eta$, since $1-F^2\le2(1-F)=\eta^2$. Hence $\|U_{x,\theta}-U_{x,\theta'}\|_{\mathrm{op}}\le3\eta\le3c_0\,|\langle x,\theta-\theta'\rangle|/\sigma$, since $\eta=\sqrt{2-2F}\le c_0|\langle x,\theta-\theta'\rangle|/\sigma$ as established above. Inverses satisfy $\|U^\dagger-U'^\dagger\|_{\mathrm{op}}=\|U-U'\|_{\mathrm{op}}$, and controlled versions $\mathrm{ctrl}\,U-\mathrm{ctrl}\,U'=|1\rangle\langle1|\otimes(U-U')$, so both inherit the bound.

\subsection{Proof of Lemma~\ref{lem:hybrid}}
Apply the hybrid method~\citep{BBBV1997} using the full-unitary bound in Lemma~\ref{lem:opdist}. Within a stage, fix the transcript $H_{k-1}=h$ that reaches stage $k$; it determines the action $x_k=x(h)$, the count $N_k=N(h)$, and every $\theta$-independent gate, and the fresh workspace begins in the same state under $\theta$ and $\theta'$. Let $\rho_j$ be the stage's premeasurement state when its first $j$ oracle calls use $\theta$ and the remaining $N_k-j$ use $\theta'$. Write $U=U_{x_k,\cdot}$. Adjacent hybrids apply a single differing call $W\in\{U,U^\dagger,\mathrm{ctrl}\,U,\mathrm{ctrl}(U^\dagger)\}$ to a common state. By the elementary bound $\|W\varrho W^\dagger-W'\varrho W'^\dagger\|_{\mathrm{tr}}\le2\|W-W'\|_{\mathrm{op}}$~\cite{NC2010} and Lemma~\ref{lem:opdist},
\[
\begin{aligned}
\|\rho_j-\rho_{j-1}\|_{\mathrm{tr}}
&\;\le\;2\|W_{x_k,\theta}-W_{x_k,\theta'}\|_{\mathrm{op}}\\
&\;\le\;\frac{6c_0}{\sigma}\,|\langle x_k,\theta-\theta'\rangle|.
\end{aligned}
\]
Telescoping over the $N_k$ calls and contracting the terminal measurement to total variation by the Holevo--Helstrom theorem \citep[Theorem~3.4]{Watrous2018}, the two conditional laws of stage $k$'s classical output given $h$ differ by at most $(6c_0/\sigma)\,N_k\,|\langle x_k,\theta-\theta'\rangle|$.

Across stages, hybridize the run one stage at a time. In the hybrid that switches stage $k$, every earlier stage runs under $\theta$ in both executions, so the prefix $H_{k-1}$ carries its genuine $\theta$-law and the later stages are a common classical process. Trace-norm contractivity under channels \citep[Corollary~3.40]{Watrous2018}, the triangle inequality over stages, and averaging over the $\theta$-prefix give
\[
\begin{aligned}
\mathrm{TV}(p,p')
&\;\le\;\frac{6c_0}{\sigma}\,\E_\theta\Bigl[\sum_k N_k\,|\langle x_k,\theta-\theta'\rangle|\Bigr]\\
&\;=\;\frac{6c_0}{\sigma}\sum_{t=1}^{T}\E_\theta\bigl[|\langle x_t,\theta-\theta'\rangle|\bigr],
\end{aligned}
\]
capped at $1$ as a total variation. No quantum state crosses a stage boundary, so the bound needs no coherence beyond the $N_k$ calls of a single stage.
\subsection{Proof of Theorem~\ref{thm:lbball}}
Consider the $1$-sparse instances $\theta^{(0)}=0$ and $\theta^{(i)}=2\varepsilon\,e_i$ for $i\in[d]$; all are valid inputs for every $s\ge1$. Fix $i$ and let $E_i=\{i\in\hat S\}$ be the event that the algorithm reports component $i$. Under $\theta^{(0)}$ the support is empty, so soundness gives $\hat S=\emptyset$ with probability at least $2/3$ and hence $\Prob_0(E_i)\le1/3$; under $\theta^{(i)}$ completeness at $|\theta_i|=2\varepsilon>\varepsilon$ forces $i\in\hat S$ with probability at least $2/3$, so $\Prob_i(E_i)\ge2/3$. Testing the single event $E_i$ therefore separates the two transcript laws,
\[
\mathrm{TV}(p_0,p_i)\;\ge\;\Prob_i(E_i)-\Prob_0(E_i)\;\ge\;\tfrac13 .
\]
Run $\mathsf{A}$ on $\theta^{(0)}$ and define $q_i=\sum_{t\le T}\E_{0}|x_{t,i}|$, the total weight the algorithm places on component $i$. Every action obeys $\|x_t\|_1\le\sqrt d\,\|x_t\|_2\le\sqrt d$ because $x_t\in B_2^d$, so $\sum_{i=1}^d q_i=\sum_t\E_0\|x_t\|_1\le T\sqrt{d}$ and some $i^\star$ has $q_{i^\star}\le T/\sqrt{d}$. Lemma~\ref{lem:hybrid} with $\theta=\theta^{(0)}$ and $\theta'=\theta^{(i^\star)}$, whose difference is supported on $i^\star$ with magnitude $2\varepsilon$, gives
\[
\frac13\;\le\;\mathrm{TV}(p_0,p_{i^\star})\;\le\;\frac{6c_0}{\sigma}\cdot 2\varepsilon\,q_{i^\star}\;\le\;\frac{12c_0\varepsilon}{\sigma}\cdot\frac{T}{\sqrt d},
\]
which rearranges to the claim. The bound uses only $\|x_t\|_1\le\sqrt d$ and therefore also covers restrictions of the ball, including its sphere.

\subsection{Proof of Theorem~\ref{thm:cubereglb}}
Fix $S_0\subseteq[d]$ with $|S_0|=s$ and for $\xi\in\{\pm1\}^{S_0}$ set $\theta_\xi:=\mu\sum_{i\in S_0}\xi_ie_i$; every $\theta_\xi$ is $s$-sparse with $\|\theta_\xi\|_\infty=\mu$, hence in the hypothesis class. Write $\E_\xi$ for expectation under the run against $\theta_\xi$, and define the joint average $\bar\E f=2^{-s}\sum_\xi\E_\xi f$. A lower bound on $\bar\E Z_T$ implies the same lower bound on expected regret for at least one member of the family.

\paragraph{Coordinate losses.} Since $\{-1,0,1\}^d\subseteq\cA\subseteq[-1,1]^d$, the optimal value is $\max_{a\in\cA}\langle a,\theta_\xi\rangle=\|\theta_\xi\|_1=s\mu$, attained at the sign vector, so for every $x\in\cA$,
\[
\Delta_\xi(x)\;=\;\mu\sum_{i\in S_0}\bigl(1-\xi_ix_i\bigr),\qquad 1-\xi_ix_i\in[0,2],
\]
and therefore
\[
\bar\E[Z_T]\;=\;\mu\sum_{i\in S_0}\sum_{t=1}^{T}\Bigl(1-\bar\E\bigl[\xi_ix_{t,i}\bigr]\Bigr),
\]
a sum of $sT$ nonnegative terms.

\paragraph{Information available before each action.} Fix $i\in S_0$ and $t\in[T]$. The action $x_t$ used at query round $t$ is the action of the stage containing $t$. Include the parameter-independent policy random bits in the classical prefix $W_{t-1}$ of completed stages. Then $x_{t,i}\in[-1,1]$ is a classical function of that prefix, with no intermediate measurement inside a stage; the truncated algorithm that runs $\mathsf{B}$ through those completed stages and outputs $W_{t-1}$ is a valid staged algorithm. Pair each $\eta$ with $\eta_i=+1$ against $\eta^{\oplus i}$ (the $i$-th sign flipped); there are $2^{s-1}$ pairs, $\theta_\eta-\theta_{\eta^{\oplus i}}=2\mu\,e_i$, and
\[
\begin{aligned}
\bar\E[\xi_ix_{t,i}] &=2^{-s}\!\!\sum_{\eta:\,\eta_i=+1}\!\!\bigl(\E_{\eta}[x_{t,i}]-\E_{\eta^{\oplus i}}[x_{t,i}]\bigr)\\ &\le2^{-s}\!\!\sum_{\eta:\,\eta_i=+1}\!\!2\,\mathrm{TV}\bigl(\mathrm{law}_{\eta}(W_{t-1}),\mathrm{law}_{\eta^{\oplus i}}(W_{t-1})\bigr),
\end{aligned}
\]
using $|x_{t,i}|\le1$. Lemma~\ref{lem:hybrid}, applied to the truncated algorithm with the pair $(\theta_\eta,\theta_{\eta^{\oplus i}})$, bounds each total variation by
\[
\frac{6c_0}{\sigma}\sum_{u=1}^{t-1}\E_{\eta}\bigl[\,|\langle x_u,\,2\mu\,e_i\rangle|\,\bigr]
\;\le\;\frac{12c_0\mu}{\sigma}\,(t-1),
\]
again since $|x_{u,i}|\le1$. Averaging over the $2^{s-1}$ pairs,
\[
\bar\E[\xi_ix_{t,i}]\;\le\;\min\Bigl\{1,\ \frac{t-1}{N^\star}\Bigr\},
\qquad N^\star:=\frac{\sigma}{12c_0\mu}.
\]

\paragraph{Summation.} Set $m:=\min\{T,\lceil N^\star\rceil\}$. Dropping the nonnegative terms with $t>m$,
\[
\begin{aligned}
\bar\E[Z_T] &\ge s\mu\sum_{t=1}^{m}\Bigl(1-\frac{t-1}{N^\star}\Bigr) =s\mu\,m\Bigl(1-\frac{m-1}{2N^\star}\Bigr)\\ &\ge\frac{s\mu\,m}{2} \ge\frac{s}{2}\,\min\Bigl\{\mu T,\ \frac{\sigma}{12c_0}\Bigr\},
\end{aligned}
\]
where the second inequality uses $m-1\le N^\star$ (as $m\le\lceil N^\star\rceil\le N^\star+1$) and the third uses $m\ge\min\{T,N^\star\}$. This proves the display. For the specialization take $\mu=\sigma/(12c_0T)$, so that $\min\{\mu T,\sigma/(12c_0)\}=\sigma/(12c_0)$ and, at $c_0=\tfrac12$, some $\theta_\xi$ with $\|\theta_\xi\|_\infty=\sigma/(6T)$ forces $\Reg(T)\ge s\sigma/12$.

\subsection{Proof of Theorem~\ref{thm:reglb}}
If $R>T\mu/1024$, the second term in the claimed minimum already holds. If $R=0$, zero regret under the base instance $\theta=\mu e_1$ forces $x_t=e_1$ almost surely for every $t$. For any alternative $\theta'_i=\mu e_1+(\mu/4)e_i$, the hybrid bound is then zero because $x_{t,i}=0$ throughout the base run, so the transcript law is identical; yet zero regret under $\theta'_i$ would force the distinct action $\theta'_i/\|\theta'_i\|_2$ almost surely, a contradiction. We may therefore assume $0<R\le T\mu/1024$ and set $\rho=\sqrt{64R/(T\mu)}\in(0,1/4]$.

\paragraph{Ball regret identity.} For a nonzero parameter $\vartheta$ write $B=\|\vartheta\|_2$ and $v=\vartheta/B$, so that $\max_{y\in B_2^d}\langle y,\vartheta\rangle=B$ is attained at $v$. For every $x\in B_2^d$,
\[
\begin{aligned}
\Delta_\vartheta(x)&=B-\langle x,\vartheta\rangle=B\bigl(1-\langle x,v\rangle\bigr)\\ &=\frac{B}{2}\bigl(\|x-v\|_2^2+1-\|x\|_2^2\bigr)\;\ge\;\frac{B}{2}\,\|x-v\|_2^2,
\end{aligned}
\]
the last step because $\|x\|_2\le1$. The inequality is valid for all ball actions, including interior points and zero.

\paragraph{Hard instances.} Base $\theta=\mu e_1$; alternatives $\theta'_i=\theta+\mu\rho\,e_i$ for $i\in\{2,\dots,d\}$. Each $\theta'_i$ is $2$-sparse with $\|\theta'_i\|_2=\mu\sqrt{1+\rho^2}\in[\mu,2\mu]$, hence in the hypothesis class, as is $\theta$. The alternatives are deliberately not renormalized: $\langle\theta'_i,e_1\rangle=\mu$ exactly, so the reward along $e_1$ is identical under the two instances, and $\theta-\theta'_i=-\mu\rho\,e_i$ is supported on the single component $i$.

\paragraph{Transcript statistic.} Let $v_i=\theta'_i/\|\theta'_i\|_2$, so that $\langle v_i,e_i\rangle=\rho/\sqrt{1+\rho^2}\ge0.97\rho$ for $\rho\le1/4$. Define the transcript statistic
\[
N_i\;=\;\#\bigl\{t\le T:\ x_{t,i}\ge0.4\rho\bigr\}.
\]

\paragraph{Behavior under the alternative.} A round not counted by $N_i$ has $x_{t,i}<0.4\rho$, so
\[
\|x_t-v_i\|_2\;\ge\;|\langle x_t-v_i,e_i\rangle|\;\ge\;\langle v_i,e_i\rangle-x_{t,i}\;>\;0.57\rho,
\]
and the display above gives $\Delta_{\theta'_i}(x_t)\ge\tfrac12\|\theta'_i\|_2(0.57\rho)^2\ge0.162\,\mu\rho^2\ge\mu\rho^2/7$. Writing $M=T-N_i$ for the number of uncounted rounds, the regret constraint yields $\E_{\theta'_i}[M]\le 7R/(\mu\rho^2)=7T/64$, so Markov gives $\Prob_{\theta'_i}[M>0.8T]\le(7/64)/0.8<0.14$ and
\[
\Prob_{\theta'_i}\bigl[N_i\ge0.2T\bigr]\;\ge\;0.86 .
\]

\paragraph{Behavior under the base instance.} Under the base instance $\Delta_\theta(x_t)=\mu(1-x_{t,1})$ for every $x_t\in B_2^d$, and
\[
\sum_{j\ge2}x_{t,j}^2\;\le\;1-x_{t,1}^2\;=\;(1-x_{t,1})(1+x_{t,1})\;\le\;\frac{2\Delta_\theta(x_t)}{\mu},
\]
so Cauchy--Schwarz over the $d-1$ coordinates gives $\sum_{j\ge2}|x_{t,j}|\le\sqrt d\,\bigl(2\Delta_\theta(x_t)/\mu\bigr)^{1/2}$. With $q_i=\sum_{t\le T}\E_\theta|x_{t,i}|$, Cauchy--Schwarz in $t$ and the regret constraint $\sum_t\E_\theta[\Delta_\theta(x_t)]\le R$ give
\[
\begin{aligned}
\sum_{i\ge2}q_i &\;\le\;\sqrt{\frac{2d}{\mu}}\;\sum_t\E_\theta\bigl[\Delta_\theta(x_t)^{1/2}\bigr]\\ &\;\le\;\sqrt{\frac{2dTR}{\mu}}\;=\;\frac{T\rho\sqrt d}{4\sqrt2},
\end{aligned}
\]
using $R=T\mu\rho^2/64$. Some index $i\ge2$ therefore satisfies $q_i\le(d-1)^{-1}\sum_{j\ge2}q_j\le T\rho/(2\sqrt2\,\sqrt d)$, using $d-1\ge d/2$; fix such an $i$. Each round counted by $N_i$ contributes at least $0.4\rho$ to $\sum_t|x_{t,i}|$, so $\E_\theta[N_i]\le q_i/(0.4\rho)$ and Markov gives
\[
\begin{aligned}
\Prob_\theta\bigl[N_i\ge0.2T\bigr] &\;\le\;\frac{q_i}{0.08\,T\rho} \;\le\;\frac{1}{0.16\sqrt2\,\sqrt d}\\ &\;\le\;\frac{4.42}{\sqrt d}\;\le\;\frac1{12} \qquad(d\ge3200).
\end{aligned}
\]

\paragraph{Hybrid comparison.} Apply Lemma~\ref{lem:hybrid} to the algorithm that runs $\mathsf{B}$ and outputs the indicator $\mathbf{1}\{N_i\ge0.2T\}$, a classical function of $\mathsf{B}$'s transcript, hence a valid staged-model output. The two probability bounds witness $\mathrm{TV}\ge0.86-1/12>1/3$, while the lemma, with $\theta-\theta'_i=-\mu\rho\,e_i$, bounds the same total variation by $(6c_0/\sigma)\,\mu\rho\,q_i$. Therefore
\[
\begin{gathered}
\frac13\;\le\;\frac{6c_0\mu\rho}{\sigma}\cdot\frac{T\rho}{2\sqrt2\,\sqrt d} \;=\;\frac{3c_0}{\sqrt2}\cdot\frac{T\mu\rho^2}{\sigma\sqrt d}\\ \Longrightarrow\quad T\mu\rho^2\;\ge\;\frac{\sqrt2\,\sigma\sqrt d}{9c_0}.
\end{gathered}
\]
Substituting $T\mu\rho^2=64R$ gives $R\ge\sqrt2\,\sqrt{d}\,\sigma/(576\,c_0)\ge\sqrt{d}\,\sigma/(408\,c_0)$, which implies the stated bound with its more conservative constant. All steps quantify over the full ball. We retain $d_0=3200$ and the theorem's conservative constant.


\section{Parameter Bounds, Classical Comparisons and Extensions}\label{app:extensions}

\subsection{Supplied parameter bounds}
The assumptions use $|S|\le s$ and $\mathrm{Var}(Y_x)\le\sigma^2$. A supplied sparsity bound $\bar s\ge|S|$ may therefore be used as $s$ in the ball algorithm and theorem; cap it at $d$ if necessary. Its thresholds, correction order and norm trigger all use that supplied value. Similarly, a supplied positive standard-deviation bound $\bar\sigma$ is the $\sigma$ used by QME, the cube schedule and ball initialization, and it appears in the corresponding upper bounds. These supplied values are theorem inputs. The cube policy uses no sparsity input.

\begin{remark}\label{rem:practical}
For an unknown horizon, restart at epochs of lengths $T_j=2^j$. The single-commit horizon terms sum geometrically: $\sum_{j\le J}T_j^{1/2}=O(T_J^{1/2})$ and $\sum_{j\le J}T_j^{1/3}=O(T_J^{1/3})$. Summing the phased guarantees over $O(\log(2+T))$ epochs adds at most a logarithmic factor. Use an epoch confidence allocation whose failure contributions are summable, as with $\delta_{T_j}$, and charge each restart's initialization. The main ball method estimates its norm through Lemma~\ref{lem:initialization}; the single-commit comparator instead uses the constant-factor prior norm bound in Theorem~\ref{thm:gfsphere}. Adapting the method to an unavailable variance bound or to unknown ball sparsity requires an additional procedure.
\end{remark}

\subsection{Classical lower bounds for the two geometries}\label{app:classical-comparison}

Consider a classical learner that observes one scalar reward $\langle x_t,\theta\rangle+\xi_t$ per action, with independent $\xi_t\sim\mathcal N(0,1)$. On $[-1,1]^d$, restrict $\theta$ to a fixed set of $s$ coordinates and let its entries there be $\pm T^{-1/2}$. Projecting any action onto these coordinates preserves the reward law and the regret. Even if the learner knows this set, the resulting $s$-dimensional cube problem has worst-case expected regret at least
\[
 \frac{e^{-2}}8\,s\sqrt T
\]
by \citet[Theorem~24.1]{LS2020}. This family also satisfies $\|\theta\|_1\le1$ for $T\ge s^2$.

For the full Euclidean unit ball, \citet[Appendix~A]{Dai2023} and \citet[p.~7]{AYPS2012} report an $\Omega(\sqrt{dT})$ lower bound due to Antos and Szepesv\'ari for unit Gaussian noise already when $s=1$. We compare these rates for fixed dimension and sparsity and sufficiently large $T$. More generally, \citet{ZH2025} relate information to regret for structured classical bandits, including entry-sparse and group-sparse parameters. These classical lower bounds concern sample observations. The coherent calls in Appendix~\ref{app:lower} have a different information cost, which the hybrid argument bounds directly.

\subsection{The classical pooled pipeline}
To separate the cost of estimating a mean from the choice of policy, retain the same pooled search and single commitment. This differs from the confidence-set construction of \citet{AYPS2012}. Replace each QME request in the identification procedure by a median of independent sample means. On the ball, a pool of size $r$ uses $O(\max\{1,\sigma^2r/\varepsilon^2\})$ samples per group by Chebyshev's inequality. A logarithmic number of groups suffices for confidence amplification. The precision-dependent part of the level sum is
\[
\sum_j\min(2^j,2s)\,d2^{-j}
=O(d\log(2s)).
\]
There is a matching order for the balanced worst-case active tree, and the expression remains of order $d$ when $s=1$. With a constant-factor norm calibration as in Appendix~\ref{app:singlecommit}, balancing the exploration term of order $Bd\sigma^2\log(2s)/\varepsilon^2$ against the directional commit term of order $Ts\varepsilon^2/B$ gives the resolution-dependent rate $\widetilde O(\sigma\sqrt{sdT})$. The corresponding query floors must still be retained for an all-regime statement. This calculation compares the same identification--commit pipeline under two statistical costs. Comparisons with other classical policies additionally depend on their action geometry, feedback and parameter assumptions.

\subsection{Other action sets}
\begin{remark}\label{rem:generalA}
Experimental design offers a route to coordinate estimation without the present pool structure. For a design distribution $\mu$, write $M_\mu=\E_\mu[xx^\top]$ and
\[
H_*^2(\cA)=\inf_\mu\max_i(M_\mu^{-1})_{ii},
\]
with the inverse restricted to designs for which it exists~\citep{PopArt2022}. The debiased functional $W_i=(M_\mu^{-1}x)_iy$ has mean $\theta_i$. If $B_{\cA}=\sup_{x\in\cA}|\langle x,\theta\rangle|$, then
\[
\mathrm{Var}(W_i)\le(M_\mu^{-1})_{ii}(\sigma^2+B_{\cA}^2).
\]
Turning this identity into a coherent coordinate verifier requires a source for the design draw and reward, together with its inverse and controls. Searching over coordinates by amplitude amplification~\citep{BBHT1998,HMW2003} would also require coherence over those verifier labels. These access requirements and the regret charged to coherent design actions are additional model choices. They are not supplied by the classically selected-action interface of the present algorithms.
\end{remark}

\subsection{A thresholded approximate-sparsity extension}
\begin{remark}\label{rem:soft}
Let $\theta=\theta_S+h$, with $|S|\le s$, $\supp(h)\subseteq S^c$ and $\|h\|_1\le\beta<\varepsilon/8$. In the pool test of Algorithm~\ref{alg:test}, retain QME accuracy $\rho\varepsilon/4$ and use threshold $\rho(\varepsilon/2+\beta)$. If a pool contains no core coordinate, its true signed sum has magnitude at most $\beta$, and an accurate estimate cannot fire. If a core coordinate exceeds $\varepsilon$, Lemma~\ref{lem:signanti} gives a core signed sum exceeding $\varepsilon$ with probability at least $1/2$. The tail changes that sum by at most $\beta$ and QME contributes at most $\varepsilon/4$, so the adjusted threshold is exceeded because $2\beta<\varepsilon/4$. Repetition yields the same type of reliable test. Every firing pool contains a core coordinate, preserving the active-tree count. This statement concerns a designated sparse core and a specified tail bound; it does not assert recovery of every coordinate exceeding a threshold in a general nonsparse vector.
\end{remark}

\begin{openproblem}\label{op:primitive}
Determine the query complexity of estimating an $s$-sparse vector to a prescribed $\ell_2$ error from a specified family of staged pooled reward oracles. Coordinate-threshold guarantees and vector-norm guarantees must be distinguished: an entrywise threshold $\varepsilon$ permits undetected $\ell_2$ mass of order $\sqrt s\,\varepsilon$. A sharper vector-estimation primitive could improve the support/refinement tradeoff, provided its informative queries can also be implemented at low regret.
\end{openproblem}

\section{Experimental Protocol}\label{app:experiments}

\subsection{Instances and comparisons}

Figure~\ref{fig:regret-comparison} compares PhasedBisection (PB) on the hypercube and PhasedDirectionRefinement (PDR) on the Euclidean ball with two classical policies, ESTC and Warm-PopArt. We draw $s$ distinct coordinates uniformly without replacement and assign independent uniform signs. We randomly permute the magnitudes
\[
  w_j=2^{-j/\max\{1,s-1\}},\qquad 0\le j<s,
\]
before assigning them to the support. We normalize $\theta$ to have $\ell_1$ norm one on the cube and $\ell_2$ norm one on the ball, rounding inward if needed. For $s>1$ the largest nonzero magnitude is twice the smallest. This family keeps the optimal mean reward fixed as $d$ and $s$ vary.

For an action $x$, write $\mu=x^\top\theta$. The reward $Y$ takes values in $\{-2,2\}$, with
\[
  p_x=\Pr(Y=2\mid x)=(\mu+2)/4.
\]
Thus $\E[Y\mid x]=\mu$ and $\operatorname{Var}(Y\mid x)=4-\mu^2$. The public bounds on the absolute mean and standard deviation are $1$ and $\sigma=2$, respectively. PDR and the classical baselines receive the declared sparsity bound $s$. PB does not require it. The simulator keeps the parameter and support private. The classical policies observe sampled rewards. PB and PDR receive estimates from the coherent source described in Appendix~\ref{app:circuits}.

Each study uses 30 trials per geometry and setting. In each trial the three methods share an instance and use separate decision and feedback streams. The main study fixes $(d,s)=(64,2)$. We vary $s$ over $1,2,4,8$ at $d=64$ and $d$ over $16,32,64,128,256$ at $s=2$. Within each geometry, the three samples at $(64,2)$ are independent. We report means and sample standard deviations separately for each group of 30 trials.

\begin{figure*}[t]
\centering
\includegraphics[width=\textwidth]{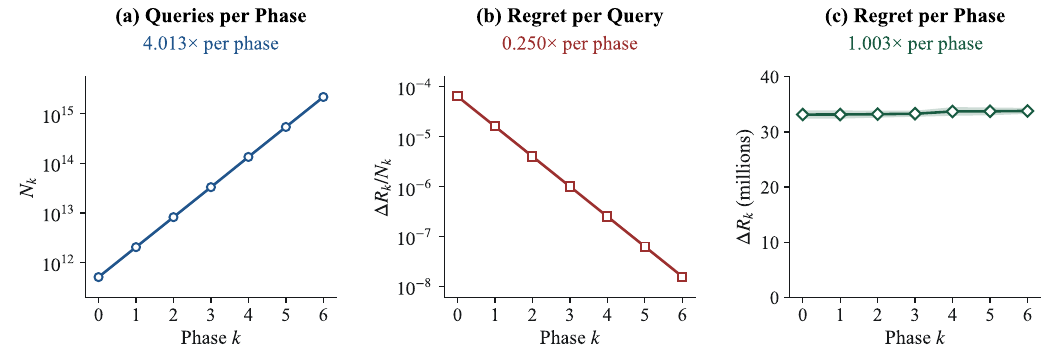}
\caption{PDR refinement on the ball at $d=64$ and $s=2$. Each point averages 30 trials. Shading extends one sample standard deviation on either side. Panel (b) averages the within-trial ratios of phase pseudo-regret to query count. Multipliers are geometric means of the six successive ratios of plotted means. Initialization and the unfinished phase $7$ are excluded here and included in the cumulative curves.}
\label{fig:pdr-phases}
\end{figure*}

\subsection{Classical exploration and tuning}

Both classical policies explore with independent actions $x=\xi a$, where $\xi$ is a uniform sign. On the cube, $a$ is a uniform row of a $d\times d$ Sylvester Hadamard matrix. All tested dimensions are powers of two. On the ball, $a$ is a uniform coordinate vector. Write $h=1$ on the cube and $h=d$ on the ball. The design second moment is $Q=\E[xx^\top]=I_d/h$. Below, $T=T_\star=10^{16}$ and all logarithms in the tuning rules are natural.

\paragraph{ESTC.}
Following \citet{HLW2020}, we use an exploration block of length
\[
 n_E=\left\lceil
  \bigl(2\sigma^2s^2 h^2 T^2\log(2d)\bigr)^{1/3}
 \right\rceil.
\]
With design matrix $X$ and reward vector $y$ from this block, we minimize
\[
 \frac{\|y-Xb\|_2^2}{n_E}+\lambda_E\|b\|_1,
 \qquad \lambda_E=4\sigma\sqrt{\frac{\log d}{n_E}}.
\]
The fit uses the empirical Gram matrix. On the ball this gives coordinatewise soft thresholding. On the cube we use coordinate descent and verify a subgradient norm at most $10^{-3}\lambda_E$.

\paragraph{Warm-PopArt ETC.}
The Warm-PopArt curves use the two-block procedure of \citet{PopArt2022}. Each block has failure budget $\delta/2$ for $\delta=0.01$. Let $L=\log(4d/\delta)$ and set
\[
 n_W=\left\lceil 4\bigl(s^2\sigma^2 hT^2L\bigr)^{1/3}\right\rceil.
\]
The first block uses $\lfloor n_W/2\rfloor$ observations and the second uses the remainder. Given a pilot $b$, each observation contributes the vector
\[
 Z=b+Q^{-1}x(Y-x^\top b).
\]
The first block starts at $b=0$. Its thresholded estimate supplies the pilot for the second block. For a block of length $n$, take $v=h(r^2+\sigma^2)$ with $r=1$ in the first block and $r=\sigma$ in the second. In each coordinate $i$, solve the Catoni equation
\[
 \sum_{j=1}^{n}\psi\bigl(c(Z_{ji}-u)\bigr)=0,\qquad
 c=\sqrt{\frac{2L(n-2L)}{n^2v}},
\]
where $\psi(z)=\operatorname{sign}(z)\log(1+|z|+z^2/2)$. Set $\lambda=2\sqrt{vL/n}$. We set the coordinate to zero if $|u|\le\lambda$. Otherwise, we bisect until the bracket lies outside $[-\lambda,\lambda]$ and has width at most $(\lambda-\sqrt{2vL/(n-2L)})/2$. We return its rounded midpoint after verifying the same bound on the absolute error.

\paragraph{Simulation of exploration and commitment.}
For each base row $a$, the transformed reward $\xi Y$ is conditionally independent of $\xi$ since
$\Pr(\xi Y=2\mid a,\xi)=(a^\top\theta+2)/4$.
We sample multinomial row counts and, conditional on them, independent binomial counts of positive signs and positive transformed rewards. The former determine exploration pseudo-regret and the latter, together with the row counts, determine both fits. Accumulating counts between observation times preserves the joint law without enumerating every play. Each play still costs one round. After fitting, both policies commit to the coordinatewise signs on the cube or to the normalized estimate on the ball. A zero coordinate has sign zero, and a zero vector on the ball gives the first coordinate vector.

\subsection{Quantum requests and regret accounting}

The adaptive studies sample the full ideal measurement distribution of bounded-reward quantum amplitude estimation (QAE), including its tails. Appendix~\ref{app:circuits} gives the planner and decoder. The simulator samples the phase bins directly, so the largest requests do not require explicit state vectors. PB and PDR use the same global $\delta$ as Warm-PopArt. Statistical operation $m$ receives $\delta/(2m^2)$, split among its constituent requests as in the algorithms. The expected-regret bounds use horizon-dependent confidence and padded query budgets. The experiments instead use fixed confidence and count the source calls of the implemented estimator.

For $M$ phase bins and $R$ independent votes, a complete nontrivial request costs $R(2M-1)$ calls. Here $R$ denotes a vote count. A request with tolerance at least $2$ returns zero without a call by the known reward range. If the budget expires during a request, we charge all executed calls and deliver no estimate. For each segment of $q$ calls at $x$, including a final interrupted segment, we add $q(\mu^\star-x^\top\theta)$ to cumulative pseudo-regret, where $\mu^\star$ is the optimal mean for that draw.

We record 146 prefixes of each run, including zero and all $m10^j\le T_\star$ for $m=1,\ldots,9$ and integers $j\ge0$. The policy always uses the original $T_\star$. Earlier points therefore describe the history of the same run. The growth references in the sweeps use the measured mean at the smallest abscissa $z_0$ times $f(z)/f(z_0)$. For PB and PDR, respectively, $f$ is $s^2$ and $s$ in the sparsity sweep, and $\log d$ and $\sqrt d$ in the dimension sweep. These curves isolate individual factors in the bounds. The finite grids at a single budget do not identify asymptotic exponents.

\subsection{What accounts for the shapes of the curves?}

In all 30 main cube trials, PB recovered the signed support in phase $k=3$, between queries $95{,}171{,}212$ and $108{,}872{,}380$. Later probes retained every correct sign and varied only coordinates with zero coefficient. Each such probe earned the optimal mean, explaining the plateau despite continued queries.

On the ball, initialization contributed $7.645\times10^9$ of the $7.908\times10^9$ mean terminal pseudo-regret in the main study, or $96.69\%$ using unrounded means. Figure~\ref{fig:pdr-phases} separates the subsequent cost into query count and regret per query. A refinement phase includes detection, estimation of the incumbent value and coordinate refinement, often over several fixed-action stages. For trial $i$ and phase $k$, let $N_{ik}$ and $D_{ik}$ denote its calls and pseudo-regret. We average $N_{ik}$, $D_{ik}/N_{ik}$ and $D_{ik}$ separately over trials. For each resulting sequence $a_0,\ldots,a_6$, the displayed multiplier is $(a_6/a_0)^{1/6}$.

Halving the refinement scale halves both the probe radius and the target coordinate error. Their product determines the mean precision required by a probe. Across the seven complete phases, the query multiplier was $4.013$ and the per-query regret multiplier was $0.250$. Phase regret consequently changed little, with multiplier $1.003$. The near cancellation describes refinement only. For example, initialization accounted for $97.46\%$ of the increase in mean terminal PDR regret from $d=16$ to $256$. Across all three studies, initialization identified the entire support in all 300 PDR runs. These instances leave the cost of discovering weak coordinates later in refinement untested.

\section{Circuit Implementation and Noise}\label{app:circuits}

\begin{figure*}[t]
\centering
\includegraphics[width=\textwidth]{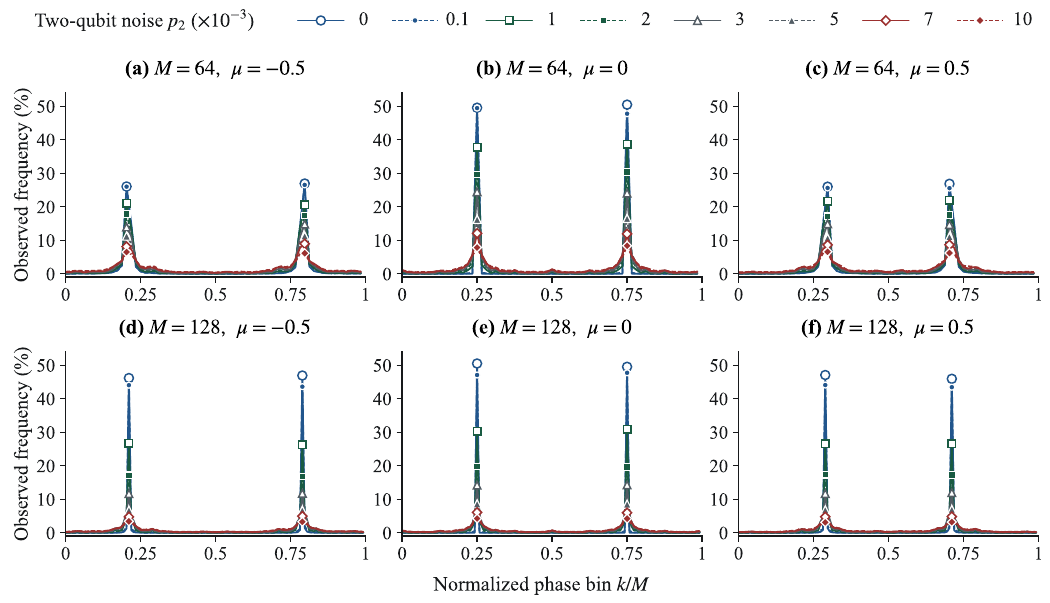}
\caption{Measured QAE phase bins for fixed binary reward means. The rows use $M=64$ and $128$ bins, with 14,000 and 30,000 votes per configuration, respectively. Symbols track the two most frequent bins at zero noise in each panel. Lines join discrete observed frequencies. The phase here is a quantum eigenphase, distinct from a bandit refinement phase.}
\label{fig:qae-bins}
\end{figure*}

\begin{table}[htbp]
\centering
\small
\begin{tabular*}{\columnwidth}{@{\extracolsep{\fill}}lrr@{}}
\toprule
Request $(\varepsilon,\alpha)$ & $(0.50, 0.10)$ & $(0.25, 0.01)$ \\
\midrule
\multicolumn{3}{@{}l}{\textit{Per vote}} \\
Phase bins $M$ & 64 & 128 \\
Total qubits & 7 & 8 \\
Phase qubits & 6 & 7 \\
Compiled depth & 2,190 & 4,374 \\
RZ gates & 825 & 1,615 \\
SX gates & 770 & 1,540 \\
X gates & 253 & 509 \\
CX gates & 417 & 813 \\
Total basis gates & 2,265 & 4,477 \\
Source calls $2M-1$ & 127 & 255 \\
\midrule
\multicolumn{3}{@{}l}{\textit{Per complete estimate}} \\
Votes $R$ & 7 & 15 \\
CX gates & 2,919 & 12,195 \\
Total basis gates & 15,855 & 67,155 \\
Source calls $R(2M-1)$ & 889 & 3,825 \\
\bottomrule
\end{tabular*}
\caption{Logical resources for the binary reward source and QAE. Each complete estimate takes the median of $R$ votes. Depth is reported per vote and excludes measurement and reset.}
\label{tab:qae-resources}
\end{table}

\subsection{A binary source and a complete QAE request}

The simulator implements the binary reward source for a fixed classical action by a single-qubit rotation $A_x=R_y(2\varphi)$, where $\varphi=\arcsin\sqrt{p_x}$. Thus
\[
 A_x|0\rangle=\sqrt{1-p_x}\,|0\rangle+\sqrt{p_x}\,|1\rangle .
\]
The two basis states encode $-2$ and $2$. The environment sets the angle privately. The algorithm accesses the operation, its inverse and their controlled versions. This construction isolates the cost of estimating a binary mean. A simulator that computes a reward from a longer random seed would also have to implement the preparation and reversible arithmetic in Appendix~\ref{app:notation}.

One vote uses phase estimation with $M=2^m$ bins \citep{Brassard2002}. After one preparation, each phase qubit $j=0,\ldots,m-1$ controls $2^j$ repetitions of $A_xZA_x^\dagger Z$, where $Z$ is the Pauli phase flip. Each repetition calls the controlled inverse and forward source once each. An inverse quantum Fourier transform followed by measurement gives a bin $b$, decoded as
\[
 V(b)=4\sin^2(\pi b/M)-2.
\]
The initial preparation and $M-1$ controlled repetitions cost $2M-1$ source calls per vote. The final estimate $\widehat\mu$ is the median of $R$ independently decoded votes.

For requested accuracy $\varepsilon<2$ and failure probability $\alpha$, the planner chooses the smallest power of two $M$ satisfying
\[
 4\left(\frac{\pi}{M}+\frac{\pi^2}{M^2}\right)
 \le \frac{\varepsilon}{2}.
\]
The ideal QAE bound gives at least $8/\pi^2$ probability of meeting this half-tolerance \citep{Brassard2002}. We choose the smallest positive odd $R$ for which
\[
 \Pr\!\left\{\operatorname{Bin}(R,1-8/\pi^2)
                  \ge (R+1)/2\right\}\le\alpha/2 .
\]
The slack in this planning rule allows for numerical error. It supplies no guarantee against accumulated gate noise. This implementation exploits the known reward range. The general mean-estimation theorem assumes only a variance bound.

\begin{figure*}[t]
\centering
\includegraphics[width=\textwidth]{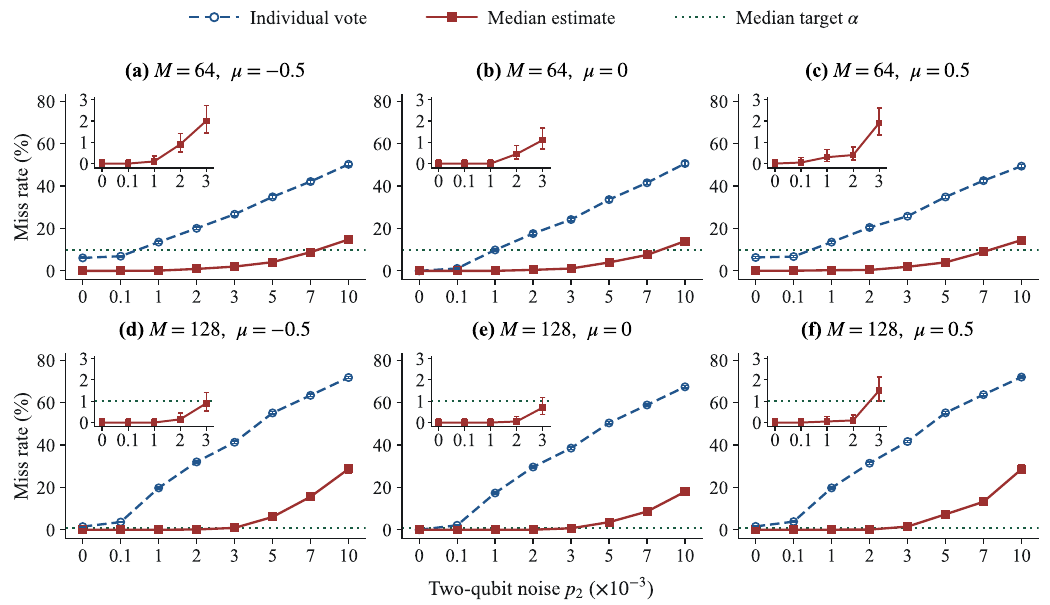}
\caption{Percentage of individual votes and complete median estimates with absolute error strictly greater than $\varepsilon$. Both series use the same measurements. Dotted lines mark the nominal target $\alpha$ for the median under ideal operation. Whiskers are pointwise 95\% Clopper--Pearson intervals. Insets enlarge the median results at the first five noise settings. Noise levels are equally spaced categories, with $p_1=p_2/10$.}
\label{fig:qae-misses}
\end{figure*}

\subsection{Gate simulation and noise model}

We expand the controlled powers and compile each vote into $R_z$, $\sqrt X$, $X$ and controlled-$X$ gates with all-to-all connectivity. Table~\ref{tab:qae-resources} reports the resulting resources for two requests. At $(\varepsilon,\alpha)=(0.50,0.10)$, $M=64$ and $R=7$. At $(0.25,0.01)$, $M=128$ and $R=15$. The respective budgets are 889 and 3,825 source calls per complete estimate. The table gives circuit depth per vote. Repetition multiplies the gate count, while elapsed time depends on scheduling and hardware.

After each compiled gate on a set $S$ of $k$ qubits we apply the local depolarizing channel
\[
 \mathcal{D}_{S,p_k}(\rho)=(1-p_k)\rho+
   p_k\,\frac{I_S}{2^k}\otimes\operatorname{Tr}_S(\rho),
\]
with tensor factors restored to their original order. Measurement and reset are ideal. We vary the two-qubit parameter over
\[
 10^4p_2\in\{0,1,10,20,30,50,70,100\}
\]
and set $p_1=p_2/10$ throughout. The effects of the two rates therefore vary together. We cross these eight settings with both requests and $\mu\in\{-0.5,0,0.5\}$, giving 48 configurations. Each uses 2,000 complete estimates, for a total of 96,000 medians and 1,056,000 votes.

For each configuration the simulator evolves the compiled circuit once to obtain a numerical measurement distribution. Independent draws from that distribution supply the votes. Reuse of this distribution reduces simulation time while preserving the logical charge of every vote. All intervals below quantify sampling uncertainty conditional on the computed distribution. They do not cover floating-point error in the gate evolution.

\begin{figure*}[t]
\centering
\includegraphics[width=\textwidth]{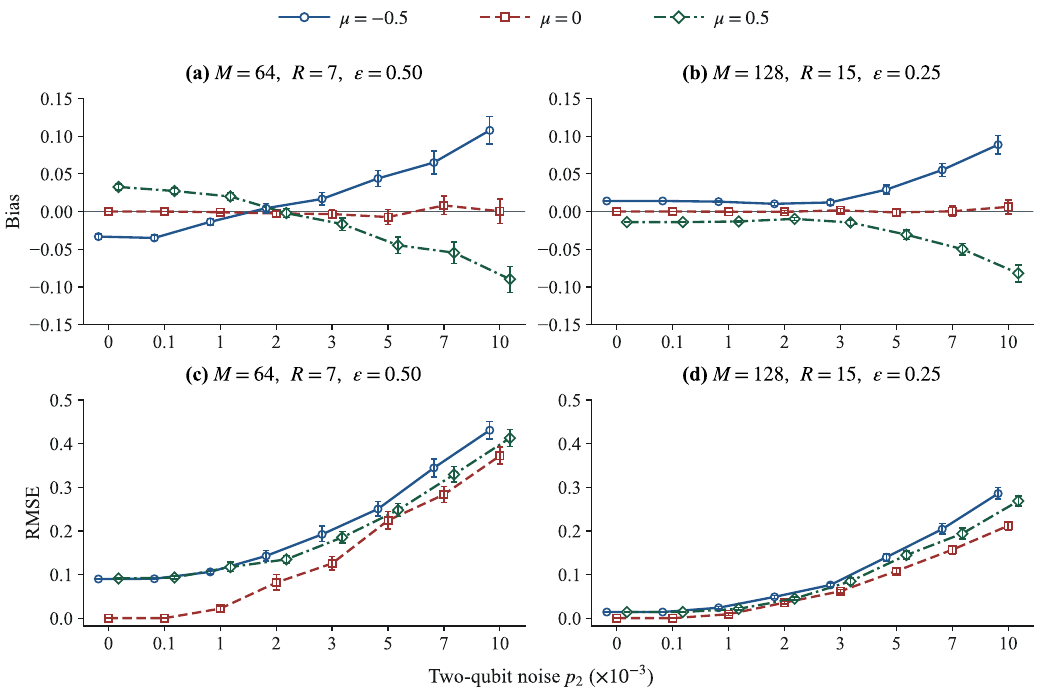}
\caption{Mean signed error (top) and root mean squared error (bottom) of 2,000 median estimates per configuration, in reward units. Whiskers give pointwise 95\% percentile intervals from 4,000 bootstrap resamples of complete estimates within each configuration. Noise settings are equally spaced categories. Small offsets separate the three means at each setting.}
\label{fig:qae-errors}
\end{figure*}

\subsection{From measured bins to estimation error}

The two eigenphases give symmetric peaks that decode to the same reward estimate. Figure~\ref{fig:qae-bins} shows how noise disperses their mass. For example, at $M=128$ and $\mu=-0.5$, bins 27 and 101 contained $93.05\%$ of votes at zero noise and $6.67\%$ at $p_2=0.01$.

We count a miss when the absolute error exceeds $\varepsilon$, applying the same criterion to $V(b)$ and $\widehat\mu$. At zero noise we observed no median misses in 12,000 estimates across six configurations. Even with zero observed misses in 2,000 estimates, the two-sided 95\% exact binomial interval for one configuration has an upper endpoint of approximately $0.184\%$.

At $p_2=0.01$, median miss rates ranged from $14.0\%$ to $14.8\%$ for $M=64$ and from $17.95\%$ to $28.70\%$ for $M=128$ across the three means (Figure~\ref{fig:qae-misses}). For $M=128$ and $\mu=-0.5$, the single-vote miss rate was $71.85\%$. Taking the median reduced this rate to $574/2{,}000=28.70\%$, still well above the nominal $1\%$ target.

For the complete estimates we also report the sample mean of $e=\widehat\mu-\mu$ and the square root of the sample mean of $e^2$ (Figure~\ref{fig:qae-errors}). At $M=128$, $\mu=0$ and $p_2=0.01$, the mean signed error was $0.0062$ while the root mean squared error was $0.212$. Errors of opposite signs can conceal the loss of accuracy in a bias plot alone.

\paragraph{When can repetition control noise?}
Suppose each independent vote falls within the requested tolerance with probability at least $1/2+\gamma$ for some $\gamma>0$. A median miss requires at least half of the votes to miss, so Hoeffding's inequality bounds its probability by $\exp(-2R\gamma^2)$. A uniform positive margin gives $O(\gamma^{-2}\log(1/\alpha))$ votes per request. Correlated errors require a corresponding concentration argument. The observed single-vote accuracy at the highest noise level does not support a uniform margin across the tested settings. The median can still help when errors split between the two tails. These fixed requests do not measure cumulative regret under noisy adaptive execution or establish a runtime advantage on hardware.

\section{Reproducibility Evidence}\label{app:reproducibility}

\subsection{Study records and randomization}

The five studies use implementation version 2.1.0. Each study bundle contains a manifest of configurations and random seeds, individual results and a summary. The following counts specify the units used in the figures.

\paragraph{Adaptive runs.}
\texttt{Main} contains 180 method runs. \texttt{Sparsity} contains 720 and \texttt{Dimension} contains 900. Each group of three runs shares a trial and an instance identifier. All 1,800 runs reached the declared budget, including the 600 PB or PDR runs whose last request ended at the budget without a delivered estimate. We retain repeated parameter draws under distinct trial identifiers. Every trajectory has all 146 observation points.

\texttt{Main} and \texttt{Sparsity} use root 2026102902. At $(64,2)$, their (cube, ball) group IDs are $(1,0)$ and $(5,1)$, respectively. The five dimensions in increasing order use roots 2026121311 through 2026121315. For each instance, NumPy's PCG64 uses a seed sequence of root, group ID, trial index and tag 0. Decisions and feedback use root, run ID, trial index, method ID and tag 1 or 2, respectively. Each study archives its ID registry.

\paragraph{Circuit requests.}
\texttt{CircuitNoiseDense} uses root 2026121302 and supplies all three circuit figures. The earlier \texttt{CircuitRequests} study uses root 2026102602 and $p_2\in\{0,10^{-4},10^{-3},10^{-2}\}$. It contains 24 configurations with 200 complete estimates each. We keep those 4,800 estimates separate from the dense study. Each circuit configuration seeds PCG64 with its root, the first four 32-bit words of the configuration hash and stream tag 2. For the error intervals we resample the medians in ascending configuration-hash order using PCG64 with seed 20261213.

\subsection{Checking the terminal values}

Table~\ref{tab:endpoints} reports each study separately at $(d,s)=(64,2)$. Mean PDR regret is $7.908\times10^9$ in the main study and $7.573\times10^9$ in the sparsity sweep. We pair methods within each study, geometry and setting. For each sweep, we divide the last unrounded mean by the first to obtain the growth factor.

\begin{table}[htbp]
\centering
\small
\begin{tabular*}{\columnwidth}{@{\extracolsep{\fill}}lrrrr@{}}
\toprule
Study & $d$ & $s$ & PB $(10^7)$ & PDR $(10^9)$\\
\midrule
Main & 64 & 2 & 6.706 (0.380) & 7.908 (0.968) \\
\midrule
Sparsity & 64 & 1 & 1.457 (0.002) & 5.446 (0.043) \\
 & 64 & 2 & 6.723 (0.245) & 7.573 (1.062) \\
 & 64 & 4 & 19.983 (2.206) & 23.107 (3.192) \\
 & 64 & 8 & 65.591 (5.800) & 32.954 (2.856) \\
\midrule
Dimension & 16 & 2 & 3.666 (0.228) & 2.879 (0.357) \\
 & 32 & 2 & 5.226 (0.257) & 5.320 (0.593) \\
 & 64 & 2 & 6.727 (0.412) & 7.763 (1.004) \\
 & 128 & 2 & 8.464 (0.380) & 12.459 (1.539) \\
 & 256 & 2 & 10.127 (0.531) & 17.725 (2.071) \\
\bottomrule
\end{tabular*}
\caption{Terminal cumulative pseudo-regret in Figure~\ref{fig:regret-comparison} at $10^{16}$ queries. Each entry gives the mean and, in parentheses, the sample standard deviation over 30 trials. Multiply both numbers by the scale in the column heading. PB runs on the cube and PDR on the ball.}
\label{tab:endpoints}
\end{table}

\subsection{Reconstructing the figures}

The script \path{plot_combined_regret_scale.py} checks Figure~\ref{fig:regret-comparison} against trial endpoints. It uses prefix means and sample standard deviations from \texttt{Main} and terminal summaries from both sweeps. For Figure~\ref{fig:pdr-phases}, \path{plot_scale_comparison.py} groups \path{figure-h1-data.csv} by trial and completed phase.

For Figures~\ref{fig:qae-bins}--\ref{fig:qae-errors}, \path{plot_circuit_figures.py} uses phase histograms, miss counts and error summaries from the dense study. Decode votes before taking the median because the decoder is nonmonotone. Table~\ref{tab:qae-resources} combines compiled counts with the repetitions per request. Logical calls, gate counts and simulation time measure different costs.

\end{document}